\pdfoutput=1
\documentclass{article}
\usepackage{arxiv}
\usepackage[utf8]{inputenc}
\usepackage[T1]{fontenc}
\usepackage{amsmath,amssymb,upgreek,graphicx,booktabs,subcaption,enumerate,microtype}
\usepackage[numbers]{natbib}

\newcommand{\citesupport}{\cite}

\usepackage[hidelinks]{hyperref}
\usepackage{doi}
\hypersetup{pdftitle={Multi-Part Sewing Pattern Generation from Garment Images for Practical Garment Fabrication},pdfauthor={Hikaru Suzuki, Takuya Igaue, Sarthak Pathak, Kazunori Umeda}}
\renewcommand{\shorttitle}{\small Multi-Part Sewing Pattern Generation from Garment Images}
\title{Multi-Part Sewing Pattern Generation from Garment Images for Practical Garment Fabrication}
\date{}
\author{\href{https://orcid.org/0009-0004-2100-9802}{\includegraphics[height=8pt]{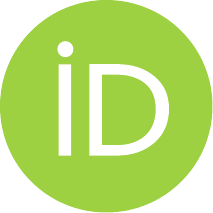}\,Hikaru Suzuki}\textsuperscript{1}\thanks{Corresponding author: \texttt{h.suzuki@sensor.mech.chuo-u.ac.jp}}
\quad \href{https://orcid.org/0000-0002-0182-834X}{\includegraphics[height=8pt]{orcid.pdf}\,Takuya Igaue}\textsuperscript{2}\quad \href{https://orcid.org/0000-0002-5271-1782}{\includegraphics[height=8pt]{orcid.pdf}\,Sarthak Pathak}\textsuperscript{3}\quad \href{https://orcid.org/0000-0002-4458-4648}{\includegraphics[height=8pt]{orcid.pdf}\,Kazunori Umeda}\textsuperscript{2}\\[6pt]
\small\textsuperscript{1}Precision Engineering Course, Graduate School of Science and Engineering, Chuo University,\\
\small 1-13-27 Kasuga, Bunkyo-ku, Tokyo, Japan\\[2pt]
\small\textsuperscript{2}School of Science and Engineering, Chuo University, 1-13-27 Kasuga, Bunkyo-ku, Tokyo, Japan\\[2pt]
\small\textsuperscript{3}College of Engineering, Shibaura Institute of Technology, 3-7-5 Toyosu, koutou-ku, Tokyo, Japan}
\begin{document}
\raggedbottom
\makeatletter
\setlength{\@fptop}{0pt}
\setlength{\@fpsep}{12pt}
\makeatother
\maketitle
\setcounter{footnote}{0}
\begin{abstract}
In this study, we propose a method for generating multiple types of sewing pattern components that can be used for actual garment fabrication from a single garment image and a part name caption specifying the generation target. In recent years, increasing diversification of apparel demand and shorter product cycles have created a growing need to reduce the lead time from product planning to production. However, sewing pattern design requires specialized knowledge and experience in garment structure and sewing, motivating the automation of this design process.
The proposed method first constructs a latent space specialized for sewing pattern geometry using only sewing pattern images. Features extracted from the garment image and part caption using Stable Diffusion are then mapped into this latent space to generate the sewing pattern of the specified component. To improve applicability to real images, we also construct a training dataset in which garment colors and patterns, wearer appearance, and backgrounds are diversified while preserving the correspondence between garment shape and the associated sewing pattern.
Within the same part category, the generated patterns reflected differences in neckline shape and panel proportions across input garments. Furthermore, the generated sewing patterns were converted to full scale, printed, and used for fabric cutting and sewing to evaluate their applicability to actual garment fabrication.
\end{abstract}
\section{Introduction}
Garment production requires understanding of garment structures and the shapes of individual components, as well as the design of corresponding sewing patterns. However, sewing pattern design requires specialized knowledge and experience in garment construction, dimensional specifications, and sewing techniques \cite{cite:lei_3d_pattern,cite:personalised_pattern_recommendation}. Therefore, creating sewing patterns for desired garments from scratch is challenging for users without expertise in pattern making \cite{cite:automatic_garment_pattern}. Even for experienced pattern makers, the ability to obtain multiple sewing pattern candidates within a short period could facilitate preliminary design studies, shape comparisons, and the exploration of new design ideas, thereby improving design efficiency and expanding design possibilities. In particular, when users wish to reproduce garments found in photographs or on the web, they must infer the shapes and dimensions of the individual garment components from their visual appearance and translate them into sewing patterns. Consequently, there is a need for technologies that reduce the burden of sewing pattern design and make it easier to produce desired garments.

\begin{figure}[!t]
    \centering
    \includegraphics[width=.5\linewidth]
        {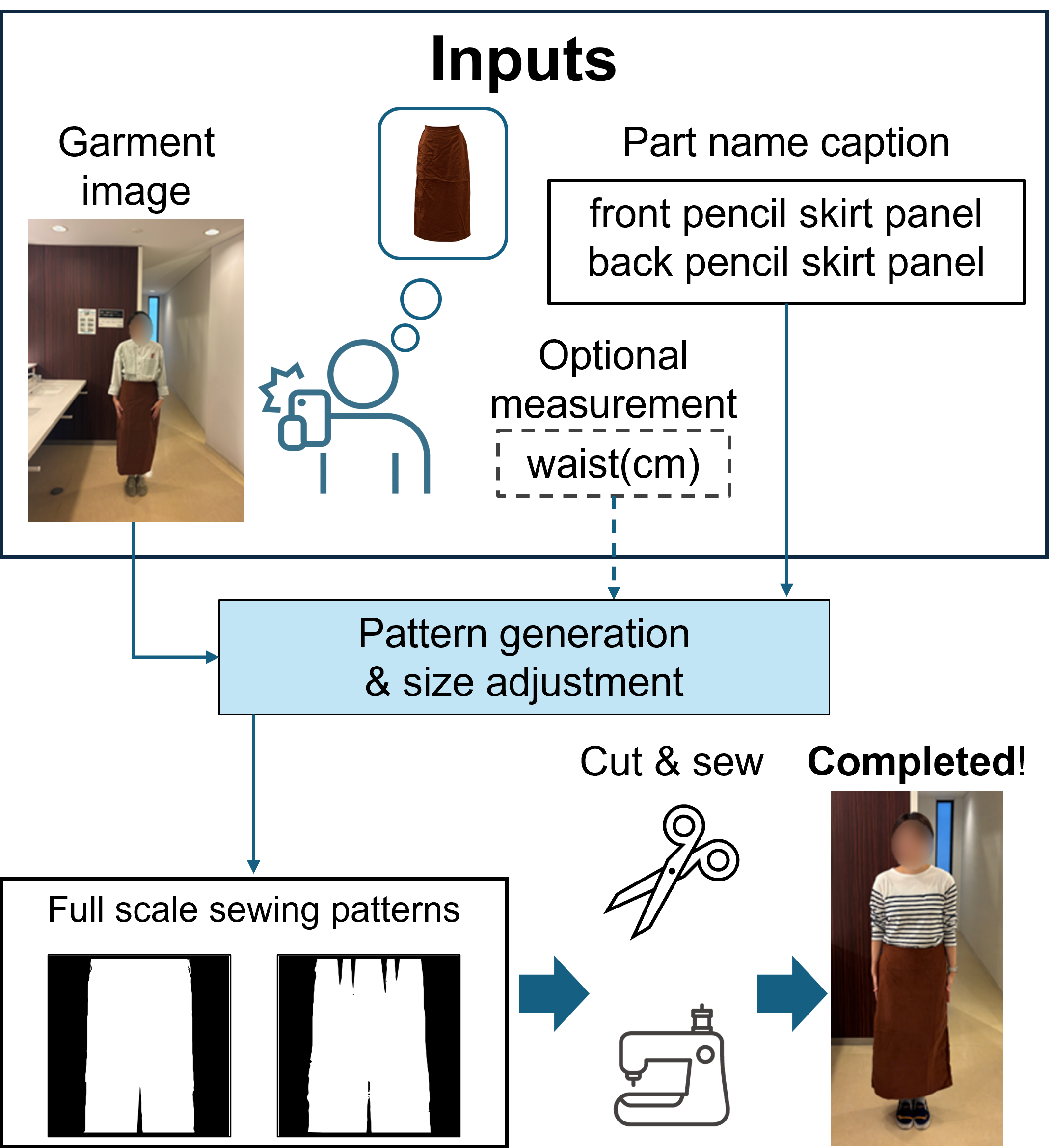}
    \caption{From a single garment photograph to a finished garment.
    Given a garment photograph and a caption naming the target pattern
    piece, the proposed method generates the corresponding sewing
    pattern. In the skirt example shown here, the front and back panels
    were scaled to match the specified waist circumference and then
    adjusted to the same length. The resulting full-scale patterns
    were used to cut the fabric and sew the skirt shown at the lower right.}
    \label{fig:study_overview}
\end{figure}

In recent years, increasing attention has been paid to methods for automatically estimating or generating sewing patterns from garment images or three-dimensional garment shapes~\cite{cite:dresswild,cite:neuraltailor,cite:pietroni2022patternmaking}. SewFormer proposes a method for estimating the two-dimensional shapes of individual fabric panels, such as front bodices, back bodices, and sleeves, as well as the sewing relationships between them, from a single image of a clothed person \cite{cite:sewformer}. The model is trained on a large-scale dataset consisting of synthetic rendered images and their corresponding sewing patterns. Although synthetic images are used for training, its applicability to real-world photographs of clothed people has also been investigated, demonstrating its ability to reconstruct sewing patterns from a single image. Similarly, PanelFormer proposes a method for estimating complete sewing patterns, including fabric panels that are occluded and cannot be directly observed in two-dimensional garment images, by exploiting symmetry and shape correspondences among visible panels \cite{cite:panelformer}. These studies have demonstrated the feasibility of estimating the shapes and sewing relationships of multiple fabric panels constituting a garment from a single two-dimensional image.

Meanwhile, advances in large language models (LLMs)~\cite{cite:brown2020gpt3,cite:chung2024flan,cite:llama3} and vision-language models (VLMs)~\cite{cite:li2023blip2,cite:liu2023llava,cite:qwen2vl} have led to the development of methods for garment generation and editing using natural language and images~\cite{cite:design2garmentcode,cite:weng2026garmentgpt}. ChatGarment estimates, generates, and edits sewing patterns by converting images or textual descriptions into JSON-formatted GarmentCode parameters representing garment types, styles, dimensions, and other design attributes \cite{cite:chatgarment}. It also enables interactive garment design through natural language instructions, such as "lengthen the sleeves," allowing users to modify garment shapes without directly manipulating sewing patterns. Thus, advances in image recognition and LLMs have facilitated the development of techniques for obtaining and editing sewing patterns from images and natural language descriptions.

To apply these methods to actual garment production, it is necessary to generate sewing patterns that accommodate diverse garment shapes and component configurations found in real-world garments while accurately reflecting the characteristics of the input garment. However, many existing methods rely primarily on synthetic images or datasets containing limited garment configurations, leaving challenges in handling the diverse shapes and appearances observed in real-world garment photographs. Furthermore, although methods for estimating multiple sewing pattern panels have been developed, unified frameworks capable of flexibly generating different types of garment components, such as bodices and sleeves, using a single model by changing only the target component type have not been sufficiently investigated.In practical applications, it is also desirable for users without specialized knowledge to obtain sewing patterns for their desired garments. However, multimodal approaches that require textual specifications of garment shapes, dimensions, and structures in addition to garment images demand detailed descriptions of the intended designs. Consequently, users must possess not only knowledge of garment structures and sewing patterns but also the ability to accurately express garment characteristics in natural language.Moreover, for generated sewing patterns to be used in actual garment production, they must not only have geometrically plausible shapes but also maintain dimensional consistency among garment components and allow the corresponding fabric panels to be sewn together. However, existing studies have primarily evaluated generated sewing patterns in terms of geometric errors relative to ground-truth patterns, the accuracy of fabric-panel shapes and sewing-relationship estimation, and garment shapes obtained through three-dimensional simulations. 
Evaluating the geometry of generated sewing patterns alone does not establish whether they can be used to cut fabric and sew it into a complete garment. This motivates the development of methods that generate patterns for garment fabrication while capturing garment-specific shape features visible in the input image and requiring only a part name from the user.

This study aims to enable users with limited knowledge of garment
construction to obtain full-scale sewing patterns for a garment they
wish to make from a photograph, using a single measurement to specify
the desired size. The reference measurement depends on the garment
type. For example, for the skirts and pants considered in this study,
the user specifies only the target waist circumference. Users can thus
obtain full-scale patterns without having to describe the garment
shape in technical terms, take multiple body measurements, or
determine the dimensions of each pattern piece individually.
Experienced pattern makers may also wish to make samples for an
initial comparison of designs before a particular wearer has been
identified. In such cases, a preset reference measurement would allow
them to make samples at the same target size and compare their
silhouettes without entering a measurement for each design. In this
study, we evaluate the shapes of the generated pattern pieces and
assess their applicability to garment fabrication by using full-scale
patterns sized to the specified reference measurement to cut and sew
garments.

The contributions of this paper are summarized as follows:
\begin{enumerate}[1)]
\item We develop a unified framework that generates sewing patterns for multiple types of garment components using a single model. The framework extracts visual features from a single garment image and requires only the target garment component type as a textual condition.

\item We construct a training dataset by processing garment images from GarmentCodeData to obtain images of clothed people with natural backgrounds and diverse human appearances, together with the corresponding part-wise sewing pattern images and garment component labels.

\item We develop a learning framework that constructs a sewing-pattern-specific latent space using only sewing pattern images and maps garment-image features extracted by a pretrained Stable Diffusion model~\cite{cite:ldm} into this latent space. This framework is designed to generate sewing patterns with appropriate contour shapes while reflecting the visual characteristics of the input garment.

\item We propose a method for obtaining full-scale sewing patterns
from a single user-specified reference measurement. By estimating
a scale factor for each piece, the method recovers the relative sizes
of the pieces and brings them to full scale without requiring the user
to specify their dimensions individually. We evaluate the method by
cutting and sewing a skirt and a pair of pants from patterns scaled
to the specified waist circumference.
\end{enumerate}

\section{Related Works}
\subsection{Automatic Sewing Pattern Generation}
\subsubsection{Sewing Pattern Generation from Garment Images}

Recovering flat sewing patterns from a single photograph requires inferring
panel geometry before draping. Body shape, pose, and fabric folds alter the
visible contours, while the wearer's body or the viewing angle can conceal
entire panels.

GarmentCode represents parametric sewing patterns as hierarchical programs
whose components can be resized or reshaped independently~\cite{cite:garmentcode}.
Built with this framework, GarmentCodeData pairs sewing patterns for
approximately 115,000 garments with their simulated 3D shapes across
different body shapes and fabric properties~\cite{cite:garmentcodedata}.
SewFactory provides approximately one million rendered images and
corresponding patterns for 19,100 garment designs, with variations in pose,
body shape, and appearance.

SewFormer uses a two-stage Transformer to predict panels and their boundary
edges, accommodating variable numbers of both. It identifies corresponding
edges across panels to infer stitching and has also been applied to real
photographs. SPnet first estimates a canonical T-pose garment image, then
predicts pattern parameters from that image to reduce the influence of
pose~\cite{cite:spnet}. PanelFormer uses symmetry and geometric
correspondence to infer occluded panels and predicts which edges are sewn
together. These methods are evaluated primarily on panel geometry,
placement, stitching, and simulated garment shape.

\subsubsection{Image and Text-Conditioned Sewing Pattern Generation}

ChatGarment fine-tunes a vision-language model to generate and edit
GarmentCode designs from images or text. DressCode combines SewingGPT for
text-conditioned pattern generation with Stable Diffusion for texture
synthesis~\cite{cite:dresscode}. NGL-Prompter describes a photographed
garment in Natural Garment Language and converts the description into
GarmentCode parameters~\cite{cite:ngl_prompter}. The designs that
ChatGarment and NGL-Prompter can express therefore depend on the
structures and parameters supported by GarmentCode.

AIpparel encodes sewing patterns with dedicated tokens, allowing a single
multimodal model to estimate patterns from images, generate them from
text, and edit existing patterns~\cite{cite:aipparel}. GarmentDiffusion
encodes panel edges as token sequences and uses a Diffusion Transformer
to generate vector patterns from text, images, or incomplete
patterns~\cite{cite:garmentdiffusion}.

Across the image-based and multimodal studies reviewed above, evaluations
emphasize agreement with reference patterns, consistency with input
conditions, and simulated garment appearance. They give less attention
to whether differences visible between garments, such as neckline shape
or garment length, are preserved in the corresponding pattern pieces.
Our study examines these differences and tests whether the generated
patterns can be scaled, printed, and used to cut and sew wearable garments.

\subsection{Data Augmentation}

Azizi et al. improved ImageNet classification by adding diffusion-generated
images to real training data~\cite{cite:synthetic_imagenet}.
Sarıyıldız et al. showed that representations learned solely from synthetic
ImageNet-class images transfer to other tasks~\cite{cite:synthetic_imagenet_clones}.
StableRep demonstrated representation learning at scale using 20 million
generated images~\cite{cite:stablerep}. Starting from real images, Zhou
et al. generated variations for classification by perturbing latent
representations obtained through diffusion inversion~\cite{cite:diffusion_inversion}.

For sewing-pattern supervision, an edited garment image must remain
consistent with its original pattern. InstructPix2Pix edits an image
according to a natural-language instruction~\cite{cite:instructpix2pix},
while the method of Lin et al. identifies the relevant editing region
without a manually specified mask~\cite{cite:learnable_regions}. In our
setting, the aim is to vary garment appearance, wearer, and background
while preserving the garment geometry associated with each reference pattern.

\section{Method}
\subsection{Overview of the Proposed Sewing Pattern Generation Framework}
\begin{figure}[!tp]
	\centering
	\includegraphics[width=\linewidth]{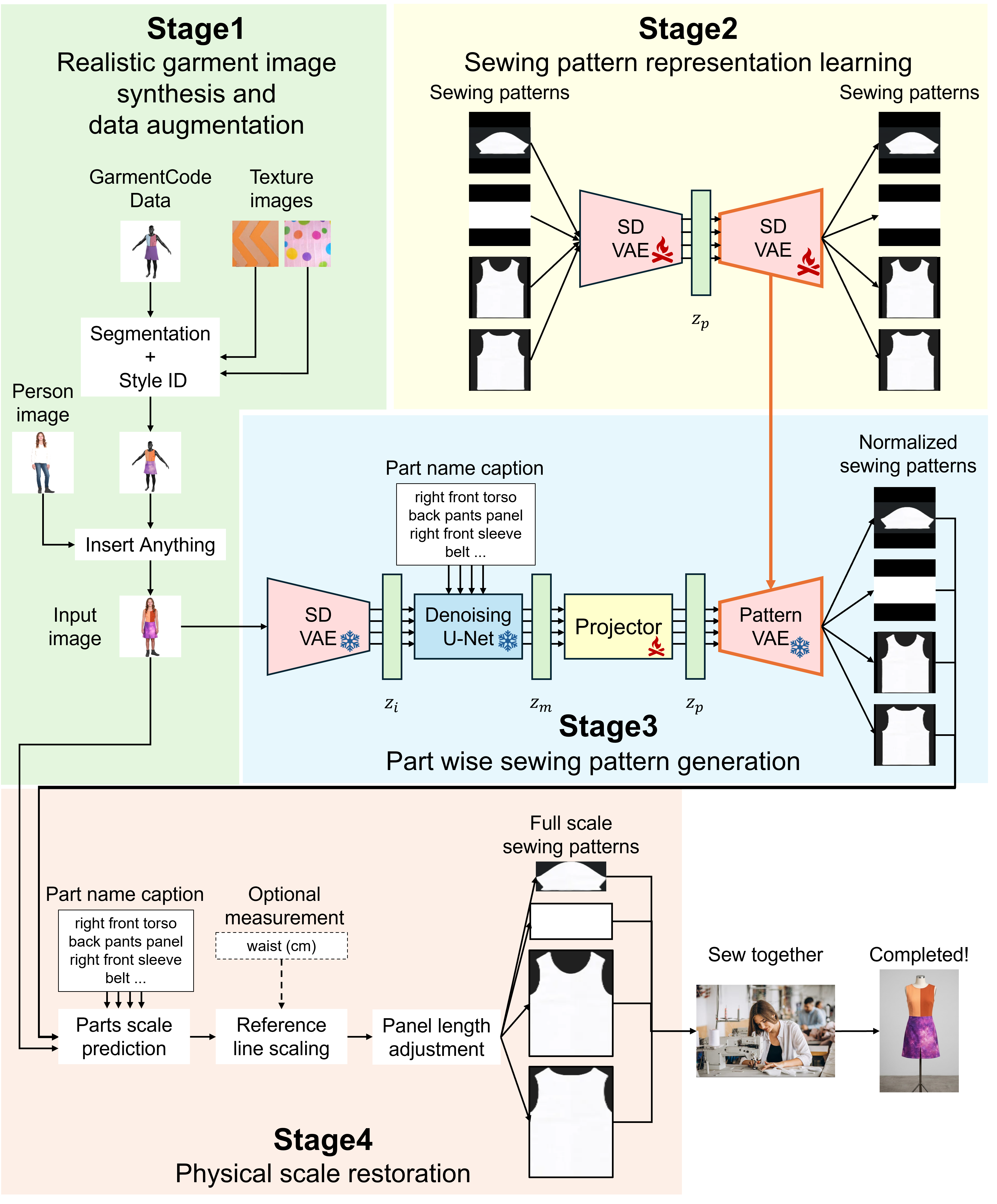}
	\caption{Overview of the proposed framework for generating sewing patterns from garment images and garment-component captions. The framework consists of four stages: realistic garment-image synthesis and data augmentation, sewing-pattern representation learning, part-wise sewing-pattern generation, and physical-scale restoration for garment fabrication. 
}
	\label{fig:method}
\end{figure}

Figure~\ref{fig:method} shows an overview of the proposed framework. The framework consists of four stages: realistic garment image synthesis and data augmentation, sewing pattern representation learning, part-wise sewing pattern generation conditioned on a garment image and component caption, and physical-scale restoration. Through these stages, the proposed method generates sewing patterns that reflect the shape characteristics of the input garment without requiring detailed textual descriptions and converts the generated patterns into physical dimensions suitable for garment fabrication.

\subsection{Stage~1:~Construction of a Paired Dataset of Garment Images and Sewing Patterns}
\label{sec:stage1}

Training the proposed model requires garment images paired with their corresponding sewing patterns. We used GarmentCodeData as the base dataset. Its garment images are rendered using computer graphics and differ in appearance from photographs of clothed people taken in real-world settings. To increase visual diversity while retaining the correspondence between garment images and sewing patterns, we transferred textures onto the garments and transferred the garments onto photographs of people. This process varied garment colors and textures, wearer appearance, and backgrounds while preserving the original garment shapes and their corresponding sewing patterns. Details of the augmentation procedure are provided in the supplementary material.

To extract individual sewing-pattern parts, we used the distinct colors assigned to the parts in GarmentCodeData. We first estimated the background color from the median pixel values along the four image borders and extracted the foreground. We then clustered the foreground pixels by hue using circular \(k\)-means~\cite{cite:macqueen1967kmeans,cite:dhillon2001spherical}, which accounts for the periodicity of hue, and applied connected-component analysis within each cluster to isolate individual parts. Each extracted part was binarized, resized to fit within a \(256 \times 256\)-pixel canvas while preserving its aspect ratio, and centered on the canvas.

We initially assigned part-name captions using shape features extracted from each binary mask: area ratio, bounding-box aspect ratio, contour complexity, convex-hull ratio, Hu moments, and row-wise and column-wise projection profiles. After standardizing the features, we classified each part using inverse-distance-weighted \(k\)-nearest-neighbor classification (\(k=5\)) with manually labeled reference samples. A prediction was rejected if its weighted voting confidence was below 0.55 or if the Euclidean distance to the nearest reference sample in the standardized feature space exceeded 5.421. The distance threshold was set to 1.25 times the 95th percentile of the nearest-neighbor distances among the reference samples. The same rejection criteria were applied to both fine-grained and coarse-grained predictions. A part was labeled \textit{other} and excluded from the training data only if both predictions were rejected.

We then refined the captions using the number and structural relationships of parts within each garment. For torso parts, the four candidates were assigned one-to-one to \textit{right front torso}, \textit{right back torso}, \textit{left front torso}, and \textit{left back torso} based on their shape similarity to the reference samples. For sleeves, front/back and left/right labels were determined from the number and ordering of sleeve parts. For trousers, these labels were determined from shape similarity and contour geometry. For skirts, garment-structure information recorded in GarmentCode was used to distinguish \textit{pencil skirts}, \textit{flared skirts}, \textit{gathered skirts}, \textit{godet skirts}, \textit{multi-tiered skirts}, and \textit{shorter-front-longer-back skirts}. Front/back labels were added where the corresponding panels could be distinguished. Panels of multi-panel flared skirts were labeled \textit{one panel of a flared multi-panel skirt}, and hem parts of godet skirts were labeled \textit{one of skirt hem of a godet skirt}.

For each target piece \(i\), the training triplet comprises the garment image
\(\mathbf{I}\), the part-name caption \(c_i\), and the normalized ground-truth
pattern mask \(\mathbf{P}_i\in\{0,1\}^{256\times256}\).
Each entry of \(\mathbf{P}_i\) indicates whether the corresponding pixel
belongs to the pattern piece.

\subsection{Stage~2: Learning a Sewing Pattern Latent Space}

As shown in Figure~\ref{fig:method}, sewing pattern generation proceeds in
two stages. Stage~2 learns a latent space that represents sewing pattern
geometry, and Stage~3 predicts the latent representation of the target
pattern from a garment image and a part caption. Learning the representation
from sewing patterns alone allows the subsequent generation task to be
formulated as the prediction of a low-dimensional latent vector.

In Stage~2, a variational autoencoder, hereafter referred to as the Pattern
VAE, is trained using only sewing pattern images. For piece \(i\), the input is the normalized ground-truth
pattern image \(\mathbf{P}_i\). The encoder
extracts features through convolutional layers and six downsampling stages,
followed by adaptive average pooling. From the resulting 256-dimensional feature vector, the encoder predicts
two 16-dimensional vectors representing the mean and log-variance of
the latent distribution. During training, the latent vector \(\mathbf{z}_{\mathrm{p}}\)
is sampled using the reparameterization trick. During evaluation, the
posterior mean is used as the latent representation. This mean also serves
as the target latent vector during Stage~3 training.

The decoder projects \(\mathbf{z}_{\mathrm{p}}\) into a
\(256 \times 4 \times 4\) feature map using a fully connected layer.
It then reconstructs a \(256 \times 256\)-pixel sewing pattern image
\(\hat{\mathbf{P}}_{\mathrm{rec},i}\) through six upsampling stages.
The same latent space is used to represent patterns for different garment
parts, including bodices, sleeves, skirts, and belts.

The Pattern VAE is trained using the following objective:
\begin{equation}
\mathcal{L}_{\mathrm{Stage2}}
=
\mathcal{L}_{\mathrm{MSE}}
+
2.0\mathcal{L}_{\mathrm{Dice}}
+
0.01\mathcal{L}_{\mathrm{KL}}.
\label{eq:stage2_pattern_vae}
\end{equation}

The MSE loss measures pixel-wise reconstruction error, while the Dice
loss measures foreground overlap and helps account for the predominance
of background pixels. The Kullback--Leibler (KL) divergence~\cite{cite:kullback1951information} regularizes
the latent distribution toward a standard normal distribution.

\subsection{Stage~3: Part-wise Sewing Pattern Generation}

In Stage~3, the Projector maps caption-conditioned garment image features
into the sewing pattern latent space learned in Stage~2. As shown in
Figure~\ref{fig:method}, the pretrained Stable Diffusion VAE encoder
encodes an input garment image
\(\mathbf{I}\in\mathbb{R}^{3\times256\times256}\).
The posterior mean is used as the image latent representation
\(\mathbf{Z}_{\mathrm{i}}\in\mathbb{R}^{4\times32\times32}\).
The tokenizer and text encoder convert the part caption \(c_i\), which
specifies the target garment part, into a text embedding.

The image latent and text embedding are fed into the Stable Diffusion
U-Net at a fixed diffusion timestep of \(t=500\). Cross-attention
incorporates the caption information into the image features, producing
the caption-conditioned feature
\(\mathbf{Z}_{\mathrm{m}}\in\mathbb{R}^{4\times32\times32}\).
The Projector takes \(\mathbf{Z}_{\mathrm{m}}\) as input without concatenating it with the text embedding. The U-Net is run once as a feature
extractor, without iterative denoising. During training, the caption
is replaced with an empty string with a probability of 0.1 to reduce
overreliance on the textual condition.

The Projector first maps \(\mathbf{Z}_{\mathrm{m}}\) to a
\(128 \times 32 \times 32\) feature map using a convolutional layer
and processes it through three residual convolutional blocks. Adaptive
average pooling reduces the feature map to \(128 \times 4 \times 4\),
which is flattened into a 2048-dimensional vector. A fully connected
layer then predicts the 16-dimensional pattern latent vector
\(\mathbf{z}_{\mathrm{p}2}\).

The Pattern VAE decoder produces the three-channel representation
\(\hat{\mathbf{Y}}_i\in\mathbb{R}^{3\times256\times256}\)
of the predicted pattern image from
\(\mathbf{z}_{\mathrm{p}2}\). During training, the Pattern VAE encoder also
encodes \(\mathbf{Y}_i\), the corresponding three-channel representation
of the ground-truth mask \(\mathbf{P}_i\), and its
posterior mean is used as the 16-dimensional target latent vector
\(\mathbf{z}_{\mathrm{p}1}\). The Projector is trained to match
\(\mathbf{z}_{\mathrm{p}2}\) to \(\mathbf{z}_{\mathrm{p}1}\) in the latent space
and \(\hat{\mathbf{Y}}_i\) to \(\mathbf{Y}_i\) in the image space.
We denote the resulting two-dimensional predicted pattern mask by
\(\hat{\mathbf{P}}_i\).

Only the Projector is optimized, using AdamW. The parameters of the
Stable Diffusion VAE encoder, text encoder, and U-Net, as well as the
Pattern VAE encoder and decoder, are kept fixed. The Stable Diffusion
VAE decoder is not used. Gradients from the image-space losses are
propagated through the fixed Pattern VAE decoder to the Projector.

The training objective combines latent-space and image-space losses:
\begin{equation}
\begin{aligned}
\mathcal{L}_{\mathrm{Stage3}}
={}&
0.02\mathcal{L}_{\mathrm{latent\text{-}MSE}}
+
0.02\mathcal{L}_{\mathrm{latent\text{-}L1}}
+
0.02\mathcal{L}_{\mathrm{latent\text{-}cos}}
\\
&+
\mathcal{L}_{\mathrm{image\text{-}L1}}
+
0.01\mathcal{L}_{\mathrm{image\text{-}MSE}}
\\
&+
\mathcal{L}_{\mathrm{mask\text{-}BCE}}
+
2.0\mathcal{L}_{\mathrm{Dice}}. 
\end{aligned}
\label{eq:stage3_loss}
\end{equation}

In Eq.~(2), the labels ``latent'' and ``image'' indicate the spaces
in which the corresponding losses are computed. In the latent space, MSE and L1 measure element-wise
differences, while the cosine loss measures directional discrepancy.
In the image space, L1 and MSE measure pixel-wise reconstruction error,
while binary cross-entropy (BCE) and Dice losses encourage agreement
between the predicted and ground-truth foreground regions.
At inference time, the model generates one sewing pattern part per
run. By changing only the input part caption, the same model can
generate different pattern parts from the same garment image.

\subsection{Stage~4: Scale Restoration and Physical Sizing}
\label{sec:stage4}

This section presents a method for converting the normalized sewing
patterns generated in Section~3.4 to full scale using a single
reference measurement. For the skirts and pants considered in this
study, the target waist circumference is the only measurement the
user needs to specify. If the user omits this measurement, for
example when making a sample without a particular wearer in mind,
the method uses a default waist circumference of 80~cm. This allows
the user to obtain full-scale patterns for cutting without entering
any measurements.

Each pattern piece is independently normalized to fit within a
\(256 \times 256\)~pixel image. The target waist circumference alone
therefore does not determine how the total waist length should be
distributed among the panels. We first estimate a restoration factor
for each piece from the garment image, the normalized pattern image,
and the part name. Applying these factors brings the pieces to a
common scale and restores their relative sizes. We then apply a
single conversion factor to all pieces of the garment so that their
combined effective waist length matches the user-specified or default
waist circumference. Finally, we adjust the panels to a common length
based on their lengths after conversion to full scale. The user can
thus obtain a set of full-scale patterns without specifying the width
or length of each piece.

For each pattern piece \(i\), the scale predictor takes three inputs:
the garment image \(\mathbf{I}\), a normalized pattern mask, and the
part name \(c_i\). The predictor concatenates a 512-dimensional garment
image feature extracted by a ResNet-18 pretrained on ImageNet, a
256-dimensional pattern image feature extracted by a four-stage
convolutional encoder, and a 32-dimensional learned embedding of the
part name. A regression network uses the resulting 800-dimensional
feature vector to predict the logarithm of the restoration factor.
At inference, the scale predictor takes the garment image \(\mathbf{I}\),
the normalized pattern mask \(\hat{\mathbf{P}}_i\) predicted in Stage~3,
and the part name \(c_i\) as inputs. The regression function
\(f_{\boldsymbol{\uptheta}}\), with parameter vector
\(\boldsymbol{\uptheta}\), predicts the log-scale factor \(\hat{z}_i\).
Exponentiating this value gives the restoration factor \(\hat{s}_i\).
\begin{equation}
    \hat{z}_i = f_{\boldsymbol{\uptheta}}
    (\mathbf{I}, \hat{\mathbf{P}}_i, c_i), \qquad
    \hat{s}_i = \exp(\hat{z}_i).
\end{equation}

Let \(w_i\) and \(h_i\) denote the width and height of the entire
pattern image before normalization, and let \(d=256\) pixels denote
the side length of the normalized image. The target restoration
factor is \(s_i^{*}=\max(w_i,h_i)/d\). We train the scale predictor
independently of the pattern generation model by minimizing the
Smooth L1 loss between the predicted log-scale factor \(\hat{z}_i\)
and its target \(\log s_i^{*}\). During training, the predictor
receives the normalized ground-truth mask \(\mathbf{P}_i\) for each piece. Applying
the predicted factor equally in the horizontal and vertical directions
preserves the aspect ratio of each piece.

For both skirts and pants, we identify the segments of each normalized
pattern contour that form the waist edge after sewing. We define the
effective waist length \(\ell_i\) of piece \(i\) as the sum of the lengths
of these segments. A waist dart is a wedge-shaped fold sewn into flat
fabric to give it a three-dimensional shape that follows the curve of
the hips. Sewing the dart brings its two sides together at the waist.
We therefore exclude both the width of the dart opening and the lengths
of its two sloping sides when measuring \(\ell_i\).

Let \(w_{\mathrm{target}}\) denote the specified waist circumference in centimeters.
The effective waist length of piece \(i\) at the restored pixel scale
is \(\hat{s}_i \ell_i\). For a skirt, the waist edges of the front
(\(\mathrm{F}\)) and back (\(\mathrm{B}\)) panels together form the
waist circumference. The conversion factor from restored pixels to
centimeters is therefore
\begin{equation}
    q_{\mathrm{skirt}} =
    \frac{w_{\mathrm{target}}}
         {\hat{s}_{\mathrm{F}}\ell_{\mathrm{F}}
          + \hat{s}_{\mathrm{B}}\ell_{\mathrm{B}}}
    \quad [\mathrm{cm/px}].
\end{equation}

For pants, the waist circumference comprises the waist edges of four
panels: left front (\(\mathrm{LF}\)), right front (\(\mathrm{RF}\)),
left back (\(\mathrm{LB}\)), and right back (\(\mathrm{RB}\)). Let
\(\mathcal{P}=\{\mathrm{LF},\mathrm{RF},\mathrm{LB},\mathrm{RB}\}\) denote this set of panels. The corresponding conversion factor is
\begin{equation}
    q_{\mathrm{pants}} =
    \frac{w_{\mathrm{target}}}
         {\sum_{i\in\mathcal{P}}\hat{s}_i\ell_i}
    \quad [\mathrm{cm/px}].
\end{equation}

We multiply the contour coordinates of each normalized piece by its
restoration factor \(\hat{s}_i\) and then by the conversion factor
\(q_{\mathrm{skirt}}\) or \(q_{\mathrm{pants}}\) shared by all pieces
of the garment. This conversion preserves the relative sizes of the
restored pieces while making their combined effective waist length
equal to the specified waist circumference.

Finally, we measure the length of each full-scale panel as the vertical
distance from its highest point to the lowest point on its hem. We use
the greatest panel length as the reference length for each garment,
considering the two panels for a skirt and the four panels for pants.
For each panel shorter than the reference length, we divide the panel
along a horizontal line that avoids darts and slits. We then shift the
lower section downward by the difference between the reference length
and the panel length, reconnect the contours across the resulting gap,
and smooth the contour locally at the joins. This adjustment brings the
panels of each garment to a common length while preserving the waist
edge and maximum width of each panel. The resulting full-scale patterns
match the user-specified waist circumference and can be used to cut the
fabric and sew the garment.

\section{Experiments}
\subsection{Experimental Setup}

We constructed the dataset for sewing-pattern generation using
GarmentCodeData, which provides rendered
images of clothed human models and the corresponding sewing patterns.
We selected 3,451 garments from this dataset and applied the method
described in Section~\ref{sec:stage1} to obtain garment images,
part-wise binary sewing-pattern images, and part-name captions
specifying the target components. For each garment shape, we prepared
five input images with different garment textures and human models.
Each ground-truth pattern image was therefore paired with five
garment images.
The resulting dataset contained 5,612 ground-truth sewing-pattern
images corresponding to 18 distinct part-name captions, yielding
28,060 samples after augmentation. We split the dataset by garment
into training, validation, and test sets in an 8:1:1 ratio. All
samples derived from the same garment were assigned to the same
split. We trained the Projector for 500 epochs and used the checkpoint
with the lowest validation loss for evaluation.

We trained the scale predictor described in Section~\ref{sec:stage4}
separately from the pattern generation model. Its training,
validation, and test sets contained 2,380, 297, and 297 garments,
respectively, with the split performed by garment ID. Each training
sample consisted of a garment image, a normalized ground-truth
pattern image, and the corresponding part name. The target
restoration factor was computed from the dimensions of the pattern
image before normalization. For the garment fabrication experiments,
we used the scale predictor checkpoint saved after 100 epochs. At inference,
the predictor received the garment image, the generated normalized
pattern image, and the corresponding part name.

All experiments were conducted on a PC equipped with a single
NVIDIA GeForce RTX 4080 GPU. The proposed method was implemented
in Python~3.12 using PyTorch~2.2.
The source code and trained model weights will be made publicly available
upon publication.

\subsection{Evaluation of the Augmented Dataset and Sewing-Pattern Generation Results}

Figure~\ref{sup:fig:result} in the supplementary material shows the results of the data
augmentation procedure described in Section~\ref{sec:stage1} for three
garment types. For each example, the figure shows, from left to right,
the GarmentCodeData rendering, the image with garment colors and
patterns modified using StyleID~\cite{cite:styleid}, and the result of transferring the
garment onto a person image using InsertAnything~\cite{cite:insertanything}. This procedure
associated the sewing patterns for a given garment shape with multiple
images that vary in garment color and pattern, wearer appearance, and
background.

To evaluate the effect of data augmentation on sewing-pattern
generation from real photographs, we compared a model trained
exclusively on GarmentCodeData renderings with a model trained
exclusively on images from the proposed dataset. The two models were
trained under identical conditions, with the training garment images
as the sole variable. Both models were evaluated on the same ten
photographs of people wearing garments made using GarmentCodeData
sewing patterns. We compared the generated and ground-truth patterns
using IoU~\cite{cite:iou}, cosine similarity between DINOv2~\cite{cite:dinov2} features, LPIPS~\cite{cite:lpips}, and SSIM~\cite{cite:ssim}.

\begin{table}[!t]
    \centering
    \caption{Sewing pattern generation performance on real photographs.Higher IoU, DINOv2 feature similarity, and SSIM values and lower LPIPS values indicate better performance.}
    \label{tab:pattern_iou_results}
    \begin{tabular}{lcccc}
        \toprule
        Training dataset & IoU & DINOv2 
                         & LPIPS & SSIM \\
        \midrule
        GarmentCodeData  & 0.609 & 0.322 & 0.479 & 0.657 \\
        Proposed dataset & \textbf{0.663} & \textbf{0.415}
                         & \textbf{0.407} & \textbf{0.739} \\
        \bottomrule
    \end{tabular}
\end{table}

Table~\ref{tab:pattern_iou_results} shows sewing-pattern generation
performance on real photographs. The model trained on the proposed
dataset achieved higher IoU, DINOv2 feature similarity, and SSIM, and
lower LPIPS than the model trained exclusively on GarmentCodeData
renderings. In the example of a right back pants panel shown in
Figure~\ref{sup:fig:pattern_result_comparison} in the supplementary material, the model trained on the
proposed dataset more clearly reproduced the outer contour and the
indentation near the top of the ground-truth pattern. These results
suggest that training on the proposed dataset helped the model
generate sewing patterns that more closely matched the ground truth
for the photographs evaluated in this study.

\begin{figure}[!t]
    \centering
    \includegraphics[width=\linewidth]{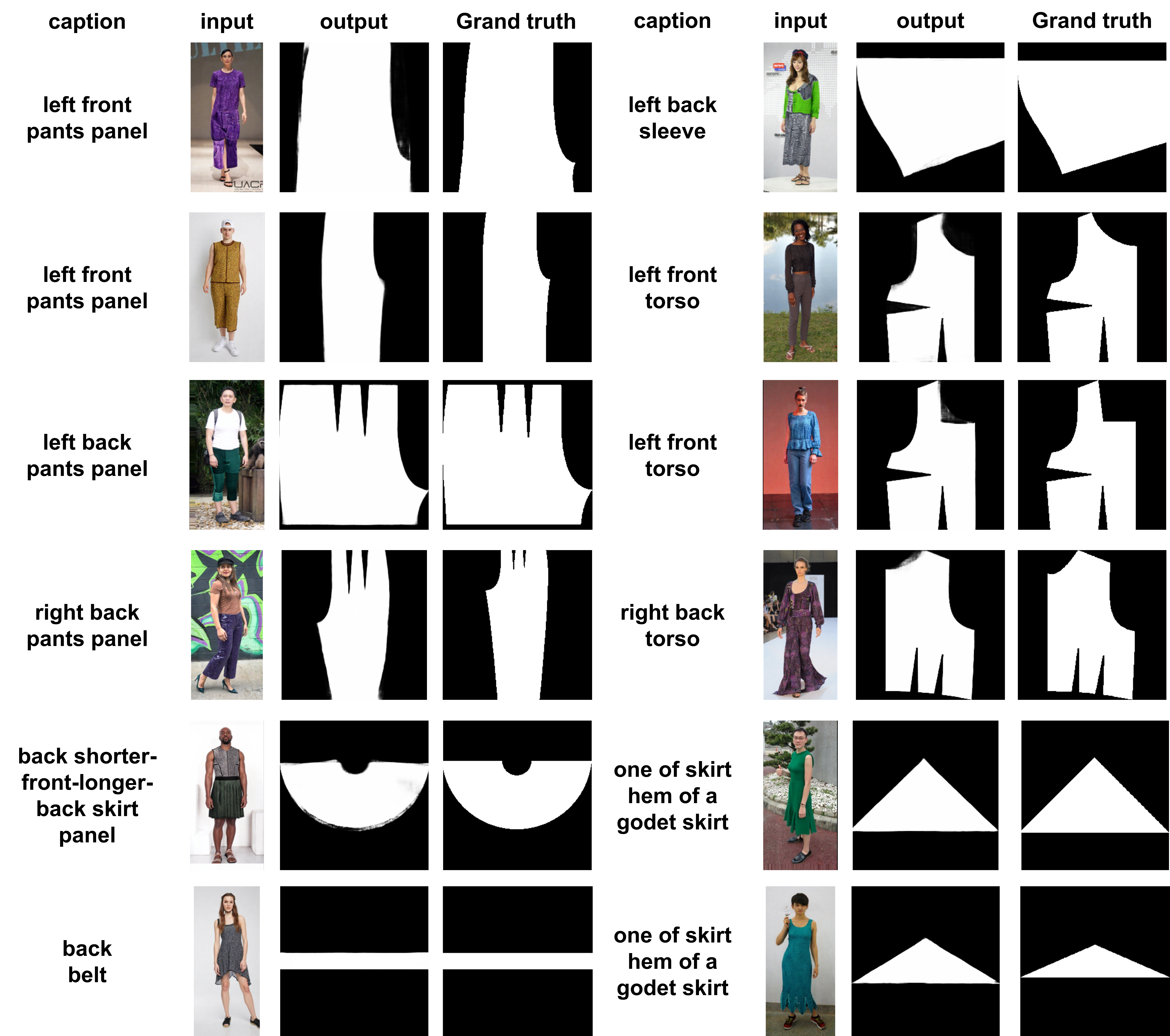}
    \caption{Sewing patterns generated from garment images and
    part-name captions using the proposed method. The ``caption''
    column specifies the target pattern piece, such as ``left front
    torso.'' The ``input'' column shows a person wearing the garment.
    The ``output'' and ``ground truth'' columns show the generated
    binary mask and the corresponding ground-truth sewing-pattern
    mask, respectively.}
    \label{fig:result}
\end{figure}

Figure~\ref{fig:result} shows examples of sewing patterns generated
from garment images and part-name captions. For the same part name,
the generated patterns varied in shape with the input garment. For
example, the generated left front bodice panels reflect differences
in neckline shape visible in the input garments, and similar
differences are present in the corresponding ground-truth patterns.
These examples show that the proposed method can generate a pattern
for the part specified by name while reflecting shape characteristics
of the garment in the input image.

\subsection{Quantitative Evaluation of Generated Sewing Patterns}
\label{Quantitative Evaluation}

We compared the three methods on the same ten photographs using
Mean Part IoU, Part Count Error, and Edge Count Accuracy.
The photographs show the authors wearing garments made from the
corresponding ground-truth patterns and were held out from
pattern-generation training. For the proposed method, we manually
selected the target part names by inspecting each photograph.
The model generated one pattern piece per requested name.
SewFormer and ChatGarment received only the photograph.
\begin{table}[!t]
\caption{Quantitative comparison of existing methods and the proposed
method on real images. Input image IDs 1--10 each identify an entire
input image used in the evaluation. Each row reports the evaluation
results for the sewing pattern images generated by the three methods
from the same input image.}
\label{tab:comparison}

\centering\small\setlength{\tabcolsep}{3pt}\begin{tabular*}{\linewidth}{@{\extracolsep{\fill}}l*{9}{c}@{}}
\toprule
& \multicolumn{3}{c}{SewFormer}
& \multicolumn{3}{c}{ChatGarment}
& \multicolumn{3}{c}{Proposed Method} \\
\cmidrule(lr){2-4}
\cmidrule(lr){5-7}
\cmidrule(lr){8-10}

Garment ID
& mIoU $\uparrow$
& Part Err. $\downarrow$
& Edge Acc. $\uparrow$
& mIoU $\uparrow$
& Part Err. $\downarrow$
& Edge Acc. $\uparrow$
& mIoU $\uparrow$
& Part Err. $\downarrow$
& Edge Acc. $\uparrow$ \\
\midrule

1  & 0.53 & 7 & 0.42 & 0.62 & 7 & 0.50 & 0.70 & 1 & 0.89 \\
2  & 0.73 & 0 & 0.00 & 0.64 & 4 & 0.00 & 0.25 & 0 & 0.75 \\
3  & 0.41 & 2 & 0.36 & 0.62 & 6 & 0.23 & 0.69 & 0 & 0.50 \\
4  & 0.67 & 2 & 0.00 & 0.76 & 0 & 1.00 & 0.83 & 0 & 1.00 \\
5  & 0.46 & 0 & 0.50 & 0.48 & 4 & 0.00 & 0.25 & 0 & 0.50 \\
6  & 0.64 & 4 & 0.50 & 0.52 & 2 & 0.71 & 0.77 & 0 & 0.94 \\
7  & 0.48 & 4 & 0.33 & 0.53 & 2 & 0.67 & 0.52 & 0 & 0.50 \\
8  & 0.53 & 4 & 1.00 & 0.57 & 2 & 0.83 & 0.69 & 0 & 0.50 \\
9  & 0.30 & 4 & 0.00 & 0.71 & 0 & 1.00 & 0.55 & 0 & 1.00 \\
10 & 0.54 & 1 & 0.75 & 0.53 & 5 & 0.36 & 0.56 & 0 & 0.33 \\
\midrule

Mean
& 0.53 & 2.80 & 0.39
& \textbf{0.60} & 3.20 & 0.53
& 0.58 & \textbf{0.10} & \textbf{0.69} \\
\bottomrule

\end{tabular*}
\end{table}

The evaluation metrics are defined as follows.

\begin{enumerate}

    \item \textbf{Mean Part IoU ($\uparrow$)}

    Mean Part IoU evaluates the shape agreement between
    each generated sewing pattern part and its
    corresponding ground-truth part.
    Since this evaluation focuses on shape rather than
    absolute size, the generated and ground-truth parts
    are first cropped using the bounding boxes of their
    respective foreground regions.
    The generated part is then scaled to the maximum size
    that fits within the bounding box of the ground-truth
    part while preserving its aspect ratio, and the
    centers of the two parts are aligned.

    Let $A$ and $B$ denote the foreground regions of
    the generated and ground-truth sewing pattern parts,
    respectively.
    The IoU is calculated as

    \begin{equation}
        \mathrm{IoU}
        =
        \frac{|A \cap B|}{|A \cup B|}
    \end{equation}

    Since the part labels used by the compared methods
    are not necessarily consistent, the IoU is calculated
    for all possible pairs of generated and ground-truth
    sewing pattern parts.
    A one-to-one correspondence is then determined using
    the Hungarian algorithm to maximize the total IoU.
    Mean Part IoU is defined as the average IoU of the
    matched sewing pattern parts within each garment.
    A value closer to 1 indicates greater agreement
    between the generated and ground-truth part shapes.

    Ground-truth parts with no corresponding generated
    part are excluded from the Mean Part IoU calculation,
    while missing and additionally generated parts are
    evaluated separately using Part Count Error.

    \item \textbf{Part Count Error ($\downarrow$)}

    Part Count Error evaluates whether the generated
    sewing patterns correctly reproduce the number
    of parts constituting the garment.
    Let $n_{\mathrm{p}}$ and $n_{\mathrm{g}}$ denote
    the numbers of generated and ground-truth sewing
    pattern parts, respectively.
    The error is defined as

    \begin{equation}
        \mathrm{Part\ Count\ Error}
        =
        \left|
        n_{\mathrm{p}} - n_{\mathrm{g}}
        \right|.
    \end{equation}

    A value closer to 0 indicates more accurate
    reproduction of the number of garment parts.

    \item \textbf{Edge Count Accuracy ($\uparrow$)}

    Edge Count Accuracy evaluates whether the geometric
    structure of each generated sewing pattern part
    is correctly reproduced.
    In this evaluation, one evaluator experienced in
    garment sewing visually inspected the shape of each
    generated sewing pattern part and manually counted
    the number of edges constituting its contour.

    Since the target part names were not specified
    in SewFormer and ChatGarment, the same evaluator
    identified the corresponding ground-truth sewing
    pattern part based on the shape of each generated
    part and compared their edge counts.

    Let $n_{\mathrm{e}}$ denote the number of generated
    sewing pattern parts whose edge counts match those
    of their corresponding ground-truth parts, and let
    $n_{\mathrm{p}}$ denote the total number of generated
    sewing pattern parts.
    Edge Count Accuracy is defined as

    \begin{equation}
        \mathrm{Edge\ Count\ Accuracy}
        =
        \frac{n_{\mathrm{e}}}{n_{\mathrm{p}}}
    \end{equation}

    A value closer to 1 indicates that the edge counts
    of the generated sewing pattern parts agree more
    closely with those of the ground-truth parts.

    Additionally generated parts that do not correspond
    to any ground-truth part are treated as incorrect
    and are included in $n_{\mathrm{p}}$.

\end{enumerate}

In this evaluation, different part-matching procedures
were adopted for Mean Part IoU and Edge Count Accuracy
because the two metrics assess different aspects of the
generated sewing patterns.
Mean Part IoU evaluates shape agreement independently
of part names, whereas Edge Count Accuracy evaluates
edge-count agreement based on the correspondence
between garment parts.
Specifically, the Hungarian algorithm was used for
automatic part matching in Mean Part IoU, while one
evaluator experienced in garment sewing manually
identified the part types and established their
correspondences based on the shapes of the generated
parts for Edge Count Accuracy.

Table~2 summarizes the results across the ten garments.
Mean Part IoU was 0.60 for ChatGarment, 0.58 for the proposed
method, and 0.53 for SewFormer. With the target part names supplied, the proposed method produced the same number of pieces as the ground truth for nine of the ten garments, yielding a mean Part Count Error of 0.10. It also achieved the highest mean Edge Count Accuracy (0.69), followed by ChatGarment (0.53) and
SewFormer (0.39).

\subsection{Evaluation through Garment Fabrication}

\begin{figure}[!t]
    \centering

    \begin{minipage}[t]{0.48\linewidth}
        \centering
        \includegraphics[width=\linewidth,height=5cm,keepaspectratio]
            {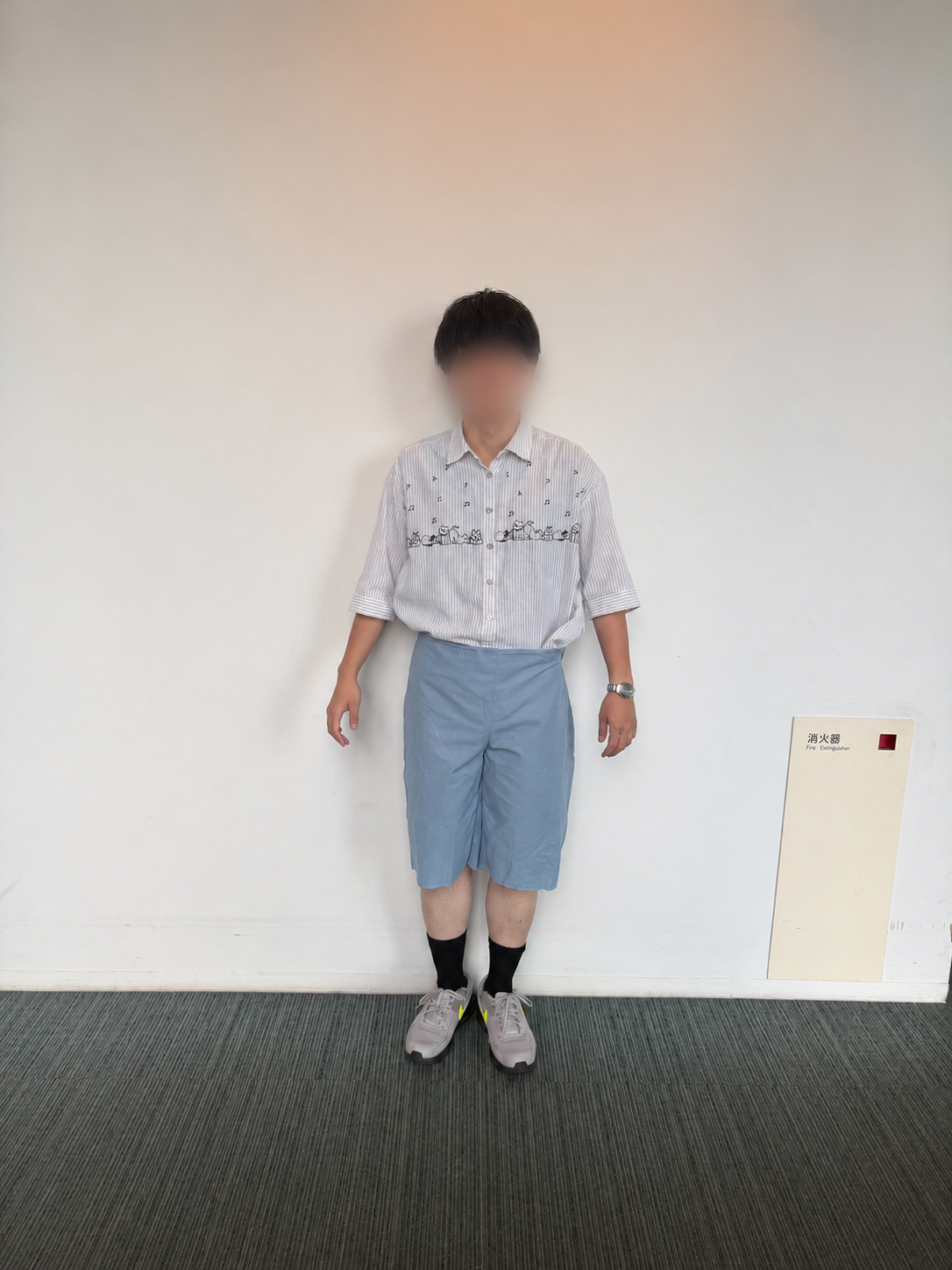}
        \par\smallskip
        {\footnotesize (a) Input garment image\par}
    \end{minipage}
    \hfill
    \begin{minipage}[t]{0.48\linewidth}
        \centering
        \includegraphics[width=\linewidth,height=5cm,keepaspectratio]
            {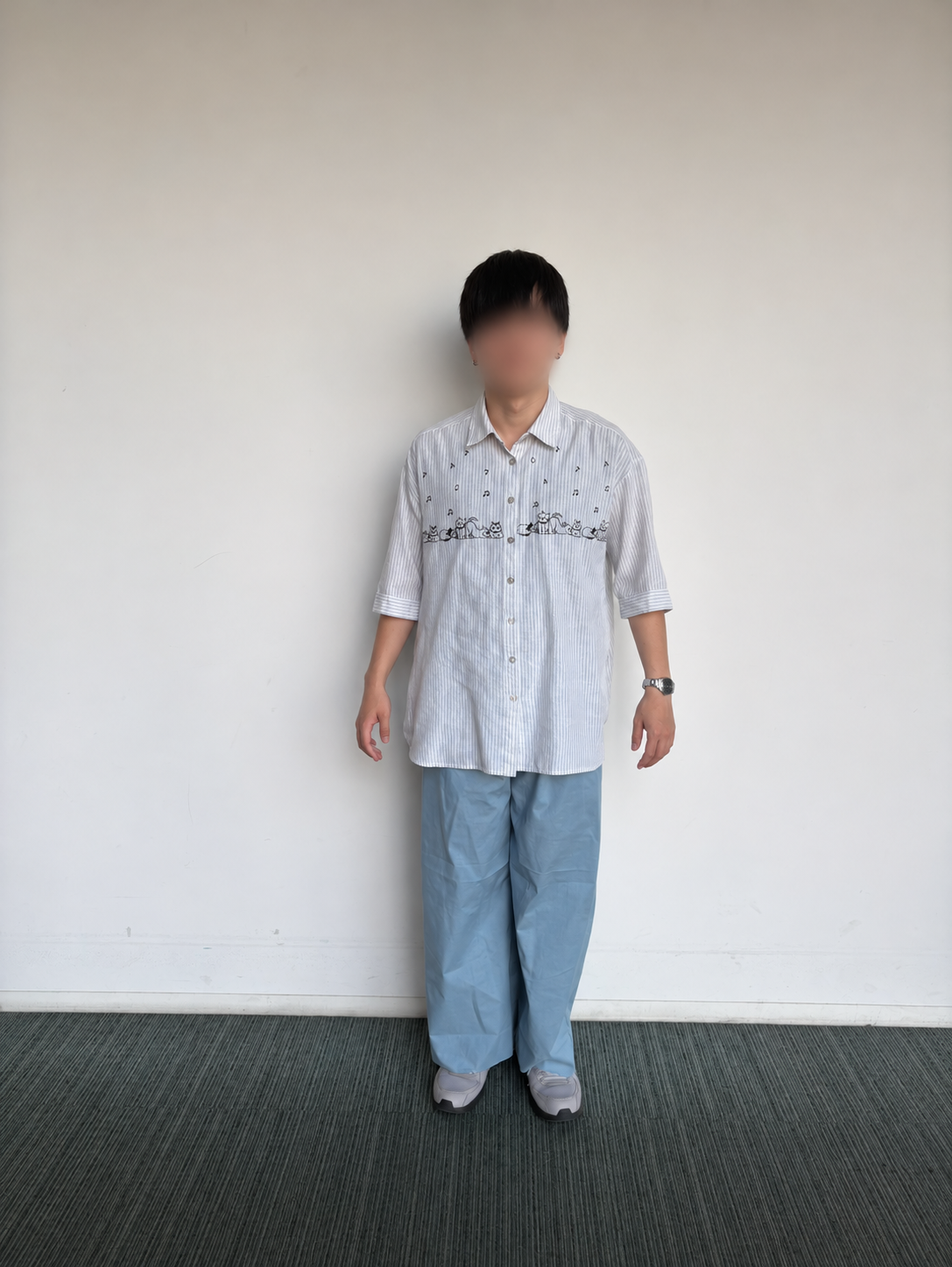}
        \par\smallskip
        {\footnotesize (b) Fabricated garment\par}
    \end{minipage}
    \par\vspace{1mm}

    \begin{minipage}[t]{0.48\linewidth}
        \centering
        \includegraphics[width=\linewidth,height=5cm,keepaspectratio]
            {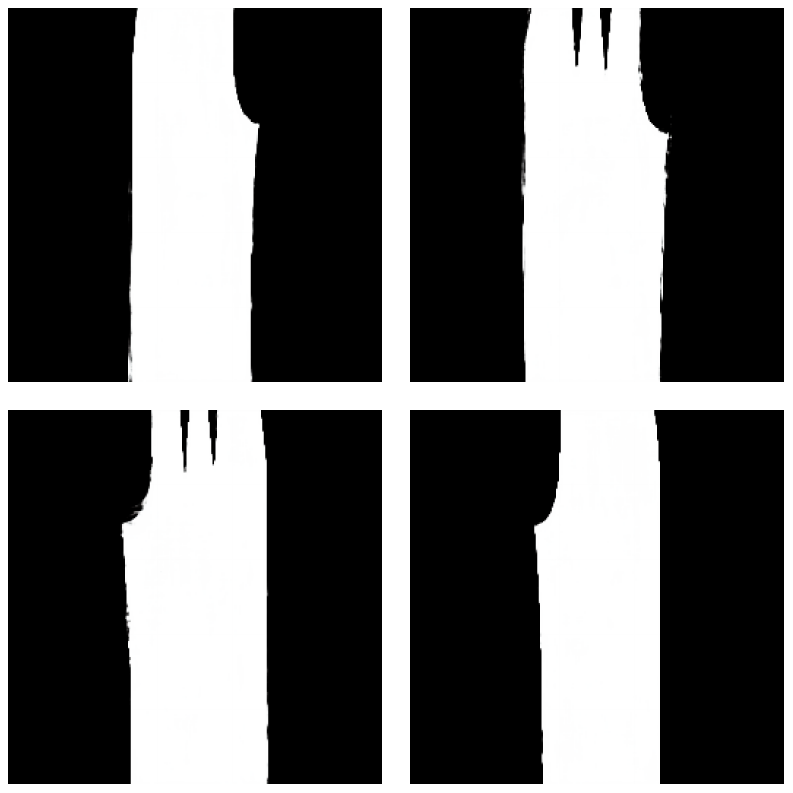}
        \par\smallskip
        {\footnotesize (c) Generated patterns\par}
    \end{minipage}
    \hfill
    \begin{minipage}[t]{0.48\linewidth}
        \centering
        \includegraphics[width=\linewidth,height=5cm,keepaspectratio]
            {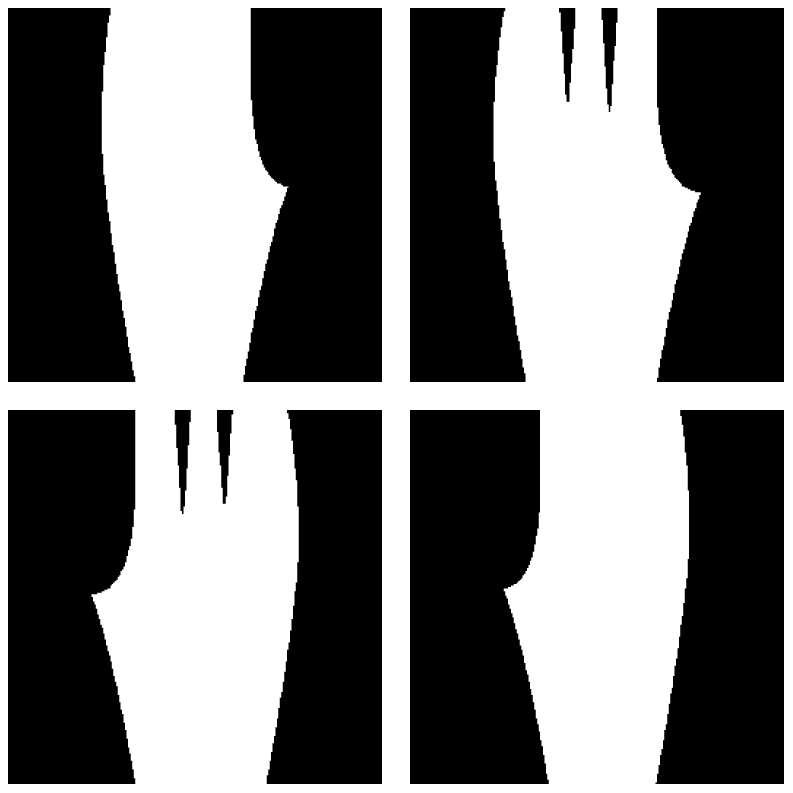}
        \par\smallskip
        {\footnotesize (d) Ground truth\par}
    \end{minipage}
    \par

    \caption{Garment fabrication using the proposed method for pants.
    (a) Input garment image.
    (b) Fabricated garment.
    (c) Generated sewing patterns.
    (d) Ground-truth sewing patterns.}
    \label{fig:garment_fabrication}
\end{figure}

\begin{figure}[!t]
    \centering

    \begin{minipage}[t]{0.48\linewidth}
        \centering
        \includegraphics[width=\linewidth,height=5cm,keepaspectratio]
            {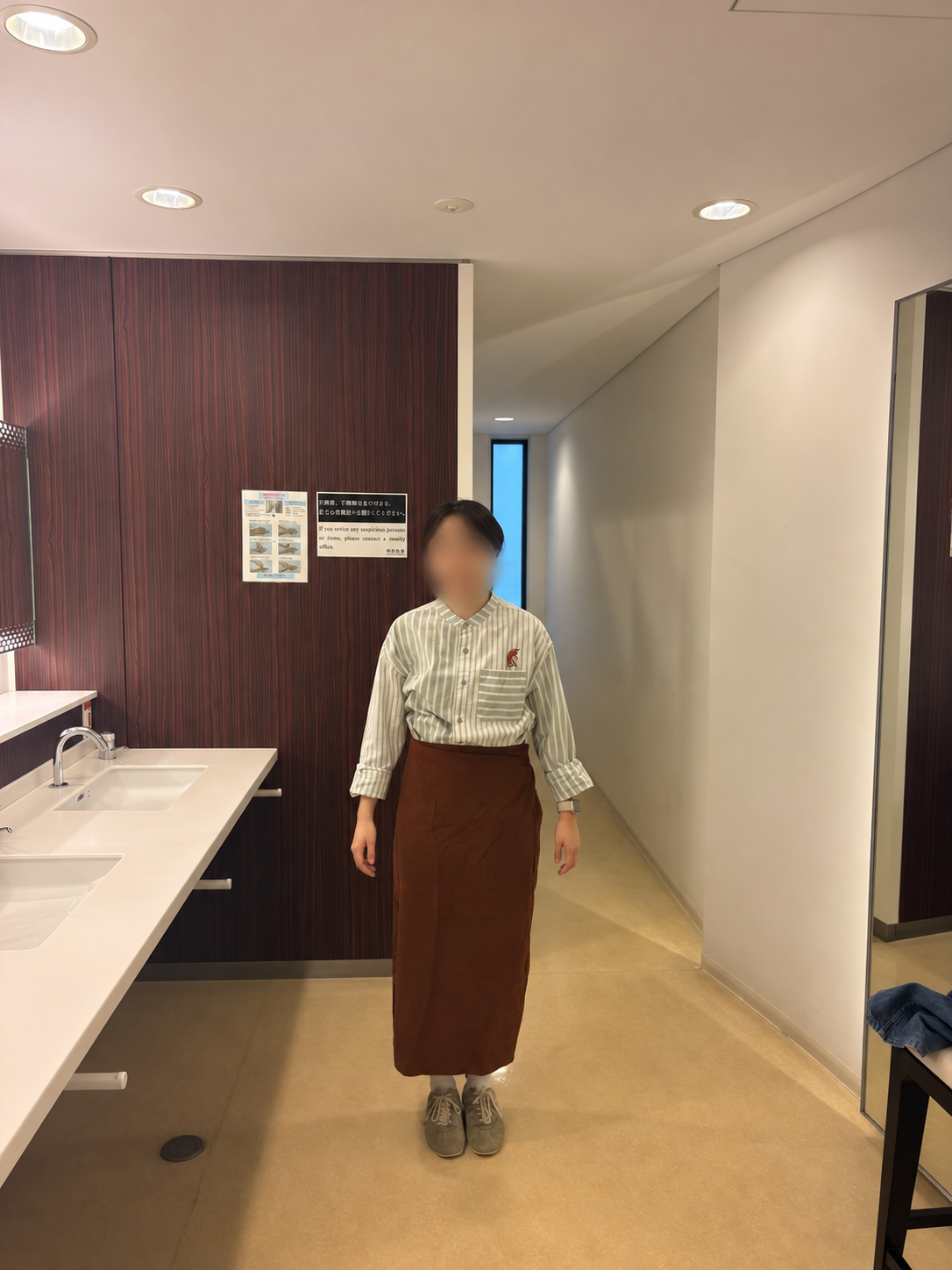}
        \par\smallskip
        {\footnotesize (a) Input garment image\par}
    \end{minipage}
    \hfill
    \begin{minipage}[t]{0.48\linewidth}
        \centering
        \includegraphics[width=\linewidth,height=5cm,keepaspectratio]
            {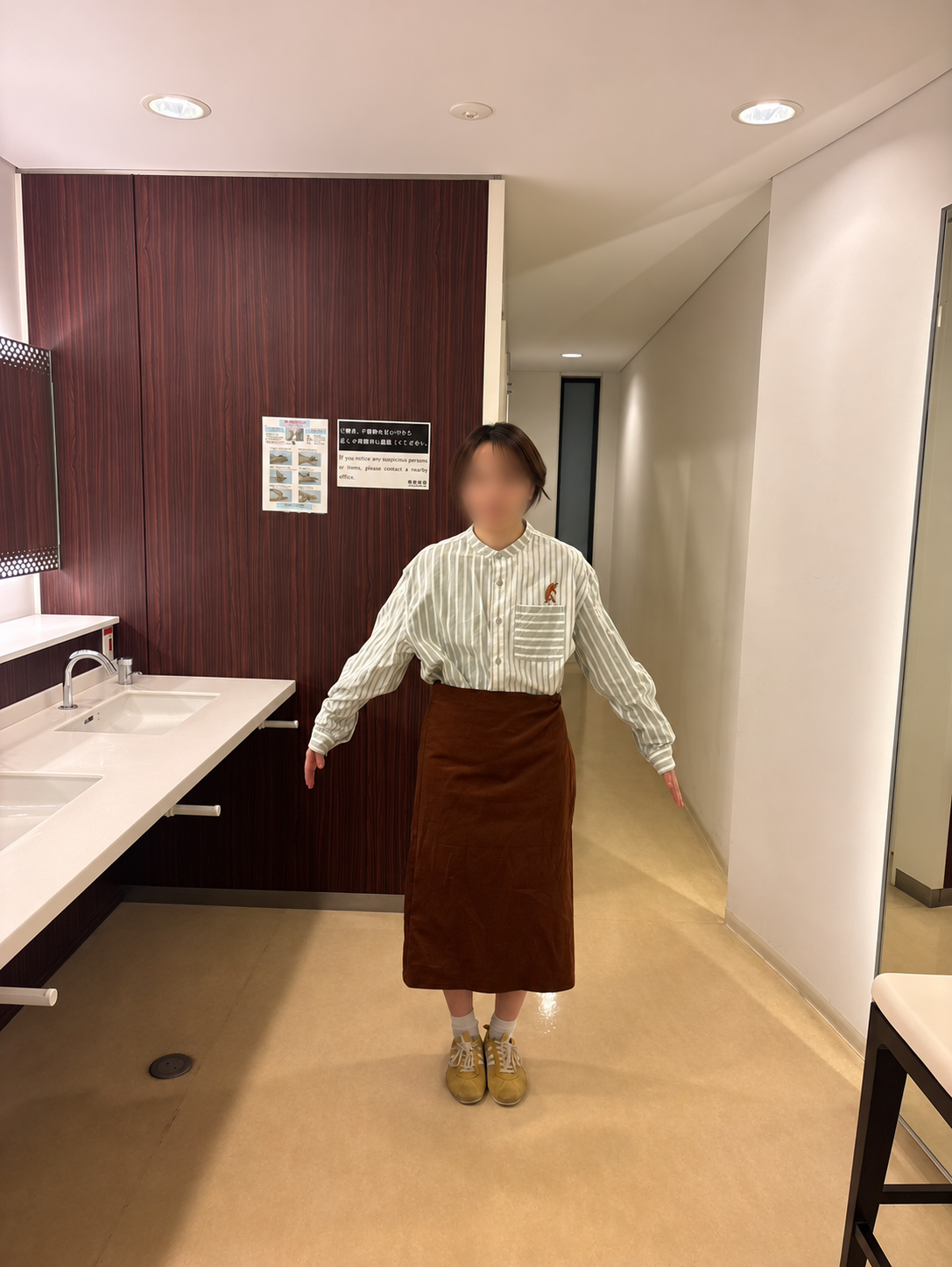}
        \par\smallskip
        {\footnotesize (b) Fabricated garment\par}
    \end{minipage}
    \par\vspace{1mm}

    \begin{minipage}[t]{0.48\linewidth}
        \centering
        \includegraphics[width=\linewidth,height=5cm,keepaspectratio]
            {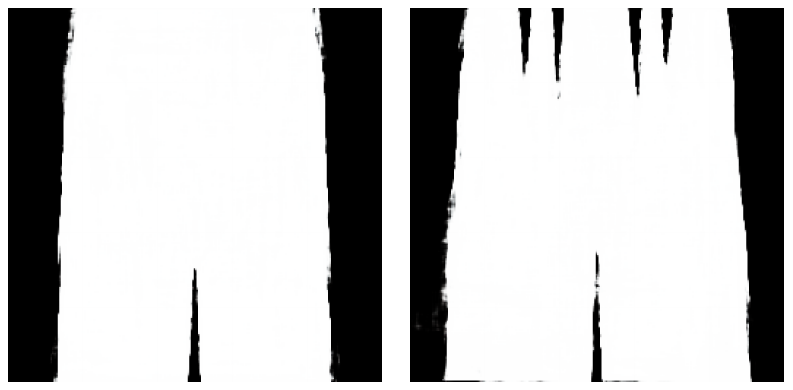}
        \par\smallskip
        {\footnotesize (c) Generated patterns\par}
    \end{minipage}
    \hfill
    \begin{minipage}[t]{0.48\linewidth}
        \centering
        \includegraphics[width=\linewidth,height=5cm,keepaspectratio]
            {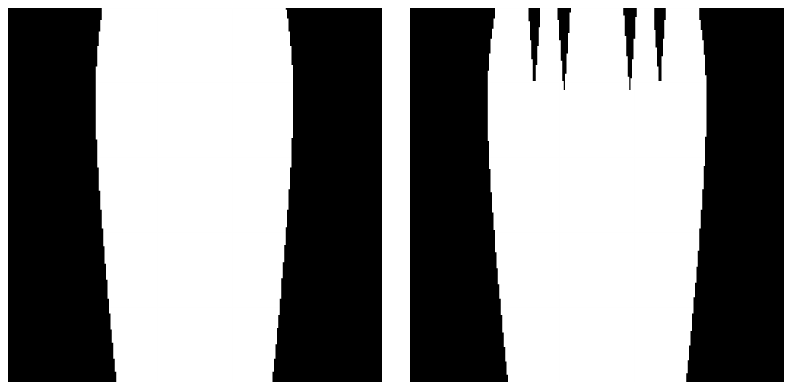}
        \par\smallskip
        {\footnotesize (d) Ground truth\par}
    \end{minipage}
    \par

    \caption{Garment fabrication using the proposed method for a skirt.
    (a) Input garment image.
    (b) Fabricated garment.
    (c) Generated sewing patterns.
    (d) Ground-truth sewing patterns.}
    \label{fig:skirt_fabrication}
\end{figure}

We evaluated whether the sewing patterns generated by the proposed method
met the user-specified waist measurement and whether they could be used
to make wearable garments. From the ten garments evaluated in Section~4.3, we selected one pair of pants and one pencil skirt for the fabrication experiments. Figure~\ref{fig:garment_fabrication} shows the fabrication
results for the pants, and Figure~\ref{fig:skirt_fabrication} shows those
for the pencil skirt. We used the photograph in panel~(a) of each figure
to generate a sewing pattern for each garment panel. Panel~(c) shows
the generated patterns before dimensional correction, and panel~(d)
shows the ground-truth patterns used to make the garment in the input
photograph. The patterns used to make both input garments had a specified
waist measurement of 85~cm. We therefore used the same target waist
measurement when applying the dimensional correction method described
in Section~\ref{sec:stage4} to the generated patterns. No target garment
length was specified. We printed the corrected patterns at full scale
and used them to cut and sew the fabric. Panel~(b) of each figure shows
the resulting garment being worn. Within each figure, the same person
wore the input and fabricated garments. The two figures show different
wearers. Both garment IDs were included in the training split for the
scale predictor.

We measured the effective waist length of each panel from the contour
coordinates of the corrected patterns. The combined effective waist
length of the body panels was 85~cm for both garments, matching the
specified value. We also compared the lengths of the corrected pattern
panels with reference lengths for the input garments. Panel length was
defined as the vertical distance from the upper edge of the body panel
to the hem. Table~\ref{tab:garment_length_comparison} presents the
provisional comparison. Pending direct measurement of the input garments,
the reference values were obtained from the corresponding ground-truth
patterns scaled to a combined effective waist length of 85~cm.
\begin{table}[!t]
    \centering
    \caption{Comparison of panel lengths between the ground-truth
    patterns for the input garments and the generated patterns
    at a combined effective waist length of 85~cm.}
    \label{tab:garment_length_comparison}
    \small
    \setlength{\tabcolsep}{3pt}
    {%
        \begin{tabular}{@{}llrrr@{}}
            \toprule
            Garment & Panel
                & \shortstack{Ground truth\\{[cm]}}
                & \shortstack{Generated\\{[cm]}}
                & \shortstack{Difference\\{[cm]}} \\
            \midrule
            Pants & \shortstack{Front\\(left/right)}
                & 58.8 & 89.3 & $+30.5$ \\
            Pants & \shortstack{Back\\(left/right)}
                & 60.7 & 89.3 & $+28.6$ \\
            Skirt & Front
                & 92.2 & 72.1 & $-20.1$ \\
            Skirt & Back
                & 93.4 & 72.1 & $-21.3$ \\
            \bottomrule
        \end{tabular}%
    }
\end{table}

For the pants, the corrected front and back panels were 30.5~cm and
28.6~cm longer than the corresponding reference panels, respectively.
This difference was also apparent in the hem position when the garments
were worn. The input pants shown in Figure~\ref{fig:garment_fabrication}(a)
reached approximately to the knees, whereas the fabricated pants shown
in Figure~\ref{fig:garment_fabrication}(b) extended to the ankles. For the pencil skirt, the fabricated garment shown in
Figure~\ref{fig:skirt_fabrication}(b) retained the narrow silhouette
and limited flare toward the hem visible in the input garment in
Figure~\ref{fig:skirt_fabrication}(a). The corrected front and back
panels were 20.1~cm and 21.3~cm shorter than the corresponding
reference panels, respectively.
In both cases, the corrected patterns met the specified waist
measurement and could be used to make wearable garments. Discrepancies
in panel length remained after dimensional correction. For the pants
in particular, the difference was visible in the hem position of the
fabricated garment when worn. Reproducing the length of the garment
shown in the input photograph remains a challenge.

\section{Discussion}
Given a single garment photograph, the same model generates different
pattern pieces by changing only the part-name caption. We scaled the
generated pieces using waist circumference as the sole reference
measurement and used them to cut and sew a wearable pair of pants
and a pencil skirt.

Figure~\ref{fig:result} shows that the model generated different
pattern shapes for different input garments given the same part name.
For example, the two left front bodice panels differ in neckline
contour, and the triangular hem panels of the godet skirts reproduce
differences in height relative to their bases. Because each caption
specifies only the part name, these examples indicate that the model
can capture the basic shape of each part category and reflect
garment-specific shape differences visible in the input image. A
single model can generate bodice panels, pants panels, sleeves, belts,
and skirt hem panels. Users can therefore select the required piece
by name and convey features such as neckline curvature and hem flare
through the garment image.

In the quantitative comparison, the proposed method achieved a Part
Count Error of 0.10 and an Edge Count Accuracy of 0.69, the best
results on both metrics among the three methods compared. Generating
one pattern piece per requested part name helps users obtain the
intended number of pieces when they know which parts are required.
Together with the shape comparisons in Figure~\ref{fig:result}, these results
support the design of the proposed method, in which the part name
identifies the piece to generate and the garment image informs its
contour.

As shown in Figure~\ref{sup:fig:result} of the supplementary material, we paired each
ground-truth sewing pattern with images that varied in garment color
and pattern, wearer appearance, and background. Training on these
pairs may reduce the model's dependence on appearance cues unrelated
to pattern geometry.
As reported in Table~\ref{sup:tab:fid_results} of the supplementary material, the FID computed
using real images from SHHQ-1.0~\cite{cite:shhq} as the reference decreased from 219.20
for the GarmentCodeData renderings to 195.63 after modifying garment
appearance with StyleID and to 34.78 after transferring the garments
onto images of people with InsertAnything. The largest decrease in
FID occurred at the garment transfer stage. Diversifying the overall
appearance of the clothed-person images, including the wearers and
backgrounds, likely contributed to bringing the distribution of the
generated images closer to that of the reference photographs.

The difference in training data was also reflected in sewing pattern
generation from real photographs. As shown in
Table~\ref{tab:pattern_iou_results}, replacing the GarmentCodeData
renderings with images from the proposed dataset increased IoU from
0.609 to 0.663. The cosine similarity between DINOv2 features and
SSIM also increased, while LPIPS decreased. In the example of a right
back pants panel shown in Figure~\ref{sup:fig:pattern_result_comparison} of the supplementary material,
the model trained on the proposed dataset more clearly reproduced the
outer contour and the indentation near the top of the ground-truth
pattern. The improvements in region overlap, as measured by IoU, and
in metrics based on image structure or features indicate that
diversifying the appearance of clothed-person images while preserving
their correspondence with the sewing patterns was effective for the
real photographs evaluated in this study.

In the fabrication examples shown in
Figures~\ref{fig:garment_fabrication} and~\ref{fig:skirt_fabrication},
we specified only the waist circumference to convert a complete set
of pattern pieces for each garment to full scale. We used the resulting
patterns to make a wearable pair of pants and a pencil skirt. In both
examples, the combined effective waist length measured on the adjusted
main pattern pieces matched the specified value of 85~cm. The proposed
method estimates a restoration factor for each piece and uses the
resulting relative sizes to determine how much each piece contributes
to the specified waist circumference. This removes the need for users
to determine the width of each piece individually, making it easier
for users with limited pattern-making experience to obtain full-scale
patterns. Using a single reference measurement can also support
prototyping before a wearer has been identified. For example, a
pattern maker could use the default waist circumference of 80~cm
to generate full-scale patterns for several skirt designs without
entering measurements, then make samples and compare their
silhouettes at the same waist circumference.

\section{Limitations}
This study has four main limitations concerning the generalizability
of the evaluation results, the reproducibility of edge counts, the
pattern structure that can be inferred from the input, and the
dimensional consistency required for garment fabrication.

First, the quantitative evaluation used photographs of ten garments
made by the authors.  but the sample
covered a limited range of garment shapes and styles. The fabrication
experiments were further limited to one pair of pants and one pencil
skirt. Both garments were held out during training of the pattern
generation model but were included in the training split of the scale
predictor. Evaluating the complete procedure on a wider range of
real-world photographs, including garments unseen by both models, is
therefore necessary to assess how well pattern generation and physical
sizing generalize together.

Second, a single evaluator with sewing experience counted the contour
edges of each pattern piece. Where two curves meet smoothly, for
example, the edge count can depend on where the evaluator places the
boundary between them. Explicit criteria for identifying edge boundaries and
an assessment of inter-rater agreement would provide a firmer basis
for interpreting this metric.

Third, the method requires the user to name the target piece and
estimates its shape from a single front-view image. Moreover, naming a back bodice or back pants panel identifies
the requested piece without providing visual evidence of its
garment-specific construction. Inferring the set of required pieces
and recovering the geometry of regions hidden from view therefore
remain open problems.

Fourth, the pieces are generated independently, and their dimensional
consistency at adjoining seams is not guaranteed after conversion to
full scale. The current procedure uses a user-specified waist
measurement to determine the physical scale and matches the vertical
heights of the panels within a garment. Panels of equal height can
still differ in length along a curved seam, and manual adjustments
were required to align fabric edges during sewing. In addition, the
panel-length discrepancies in
Table~\ref{tab:garment_length_comparison} may reflect both the
geometry of the generated pieces before correction and the subsequent
sizing procedure. Their respective contributions cannot be determined
from the final dimensions alone. Applying the same correction to
ground-truth and generated patterns would help isolate these effects,
while measuring corresponding seam lengths would assess compatibility
at the edges that are actually joined. The current waist-based
procedure has been evaluated only for skirts and pants. Extending it
to other garments will require reference measurements and seam
relationships appropriate to their construction.

\section{Conclusion}

To help users with limited knowledge of garment construction obtain
patterns for garments they wish to make, we proposed a method that
automatically generates a sewing pattern for a specified component
from a single garment image and a part-name caption. For skirts and
pants, we also converted the generated patterns to full scale using a
user-specified waist measurement. The proposed method achieved shape
agreement with the ground-truth patterns comparable to that of the
other methods evaluated and outperformed them in reproducing the
numbers of pattern pieces and contour edges. The corrected patterns
met the specified waist measurement and were used to make a wearable
pair of pants and a pencil skirt. Even at the same waist measurement,
however, the generated and ground-truth patterns differed in panel
length. For the pants, this difference was also evident in the hem
position when worn. Future work will focus on generating patterns
that more faithfully reflect the shape of the input garment and
incorporating constraints on the lengths of corresponding sewing
edges. We will evaluate these improvements through fabrication
experiments across a wider range of garments.

\setlength{\bibsep}{2pt}

\par\medskip\noindent
\begin{minipage}{\linewidth}\small Hikaru Suzuki is a second-year master’s student in the Department of Precision Mechanics, Graduate School of Science and Engineering, Chuo University. She received her bachelor’s degree from the Department of Precision Mechanics, Faculty of Science and Engineering, Chuo University, in 2025 and entered the master’s program at the same university that year. Her research focuses on generating practical sewing patterns from garment images toward the automation of garment design.\end{minipage}
\par\medskip\noindent
\begin{minipage}{\linewidth}\small Takuya Igaue is an Assistant Professor at the School of Science and Engineering, Chuo University, Tokyo, Japan. He received his B.E. from Hiroshima University in 2020, and his M.E. and Ph.D. from The University of Tokyo in 2022 and 2025, respectively, working with the National Institute of Advanced Industrial Science and Technology (AIST) during his doctoral studies. In 2025, he stayed on at The University of Tokyo as a Project Assistant Professor. His research interests include machine learning, robot vision, and three-dimensional measurement.\end{minipage}
\par\medskip\noindent
\begin{minipage}{\linewidth}\small Sarthak Pathak is an Associate Professor at the College of Engineering, Shibaura Institute of Technology, Tokyo, Japan, where he leads the Intelligent Sensing Systems Laboratory. He received his B.Tech. and M.Tech. degrees from the Indian Institute of Technology Madras in 2014, and his Ph.D. from The University of Tokyo in 2017. He then continued at The University of Tokyo as a postdoctoral researcher, including a JSPS fellowship, and as a Project Assistant Professor. From 2021 to 2025, he was an Assistant Professor at Chuo University. His research interests include robot vision, 360-degree sensing, SLAM, and three-dimensional measurement.\end{minipage}
\par\medskip\noindent
\begin{minipage}{\linewidth}\small Kazunori Umeda is a Professor at the School of Science and Engineering, Chuo University. He received his bachelor’s degree in precision machinery engineering from The University of Tokyo in 1989 and his doctoral degree in engineering from the same university in 1994. He joined the Faculty of Science and Engineering, Chuo University as a Lecturer in 1994, became an Associate Professor in 1998 and a Professor in 2006, and assumed his current position in 2026. His research interests include robot vision, range imaging, and image processing.\end{minipage}

\clearpage
\setcounter{page}{1}
\setcounter{section}{0}
\setcounter{figure}{0}
\setcounter{table}{0}
\setcounter{equation}{0}
\renewcommand{\theHsection}{supp.\arabic{section}}
\renewcommand{\theHfigure}{supp.\arabic{figure}}
\renewcommand{\theHtable}{supp.\arabic{table}}
\renewcommand{\theHequation}{supp.\arabic{equation}}
\renewcommand{\shorttitle}{Supplementary Material}
\renewcommand{\thesection}{S\arabic{section}}
\renewcommand{\thesubsection}{\thesection.\arabic{subsection}}
\renewcommand{\thesubsubsection}{\thesubsection.\arabic{subsubsection}}

\renewcommand{\thefigure}{S\arabic{figure}}
\renewcommand{\thetable}{S\arabic{table}}
\renewcommand{\theequation}{S\arabic{equation}}
\renewcommand{\thepage}{S\arabic{page}}
\begin{center}
{\Large\bfseries Supplementary Material\par}

    \vspace{4mm}

    {\LARGE\bfseries
    Multi-Part Sewing Pattern Generation from Garment Images
    for Practical Garment Fabrication\par}

    \vspace{4mm}

    {\large
    Hikaru Suzuki,
    Takuya Igaue,
    Sarthak Pathak,
    Kazunori Umeda\par}
\end{center}

\vspace{3mm}
\noindent\rule{\linewidth}{0.4pt}
\vspace{3mm}

In this supplementary material, we provide additional
details on the training data augmentation method and
the composition of the datasets used in this study.
\renewcommand{\bibnumfmt}[1]{[S#1]}
\renewcommand{\citenumfont}[1]{S#1}
\section{Training Data Augmentation and Its Evaluation}
\label{sup:sec:sup_data_augmentation}

In the main manuscript, we introduced a data augmentation
method that diversifies the appearance of clothed-person
images used for training while preserving the correspondence
between garment geometry and sewing patterns, with the aim
of enabling sewing pattern generation from real photographs.
This section describes the details of the data augmentation
method, which consists of diversifying garment colors and
patterns, transferring garments onto person images, and
selecting the generated images.

\subsection{Data Augmentation Pipeline}
\label{sup:subsec:sup_augmentation_overview}

\begin{figure}[!t]
\centering
\includegraphics[width=.99\linewidth]
{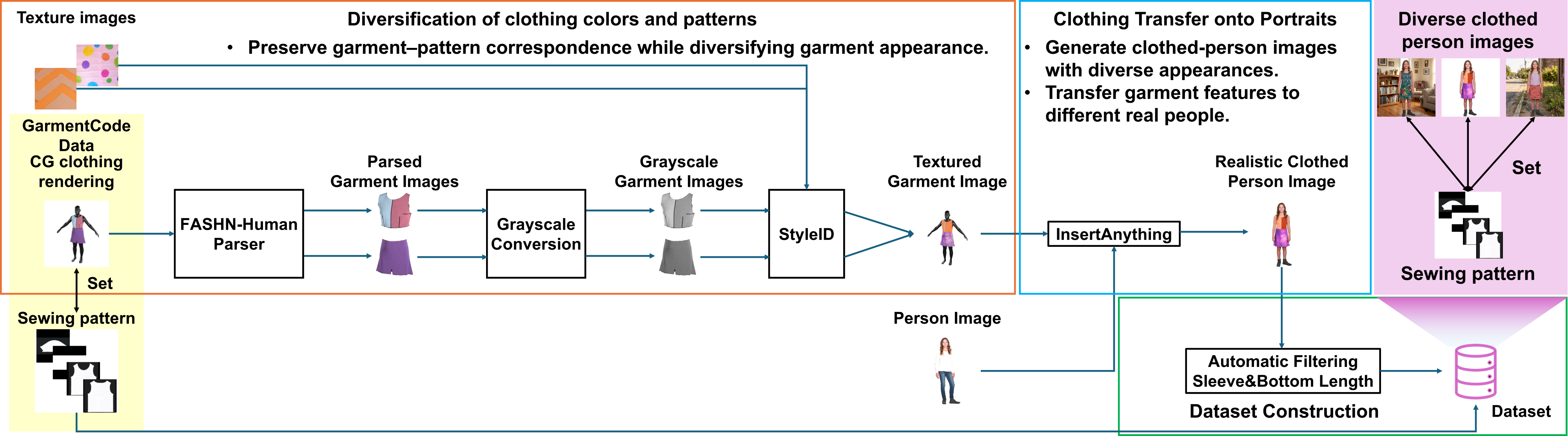}
\caption{Overview of the proposed data augmentation
method. Garment appearance is diversified using StyleID,
and the generated garments are transferred onto person
images using InsertAnything to construct realistic
clothed-person images.}
\label{sup:fig:sup_augmentation_method}
\end{figure}

An overview of the data augmentation method is shown in
Fig.~\ref{sup:fig:sup_augmentation_method}.
In this study, we construct a paired dataset with diverse
appearances of clothed-person images while preserving the
correspondence between garment images and their associated
sewing patterns in an existing dataset.
We use rendered images of clothed human bodies from
GarmentCodeData~\citesupport{sup:cite:garmentcodedata}, which contains
3D garment models, corresponding sewing patterns, and
rendered images of clothed human bodies.
This allows the sewing patterns corresponding to the
original garments to be used as ground truth even after
the appearance of the rendered images has been modified.

First, to diversify garment appearance while preserving
the correspondence between garment geometry and sewing
patterns, we extract garment regions from the rendered
images and apply different colors and patterns while
preserving garment geometry and shading.
Next, to generate clothed-person images with diverse
human appearances and backgrounds rather than being
restricted to the limited conditions of synthetic images,
we transfer the garments with modified appearances onto
garment regions in real person images.
This process generates multiple clothed-person images
with different garment colors and patterns, wearers,
and backgrounds for the same garment geometry.
However, if garment geometry changes substantially during
image generation, the correspondence with the original
sewing patterns may be compromised.
Therefore, to preserve the correspondence between garment
geometry and sewing patterns, we evaluate sleeve lengths
and lower-body garment lengths in the generated images
and exclude images with insufficient geometric
correspondence.
Through these procedures, we construct a paired dataset
consisting of clothed-person images with diverse human
appearances and backgrounds and sewing patterns
corresponding to the original garments.

\subsection{Garment Appearance Diversification Using StyleID}
\label{sup:subsec:sup_garment_appearance}

To diversify garment colors and patterns while preserving
the correspondence between garment geometry and sewing
patterns, we perform texture transfer on rendered images
of clothed human bodies obtained from GarmentCodeData.
In this study, we use front-view rendered images with a
resolution of $800\times800$ pixels for 3,451 publicly
available garments.

First, we use FASHN Human Parser~\citesupport{sup:cite:fashnhumanparser}
to extract garment regions from the rendered images.
FASHN Human Parser classifies person images into 18 types
of regions, including the background, face, hair, tops,
dresses, skirts, and pants.
Among these labels, we use those corresponding to garments.
Furthermore, we determine the intersection between the
garment regions estimated by FASHN Human Parser and the
garment masks obtained from the GarmentCodeData rendered
images to identify the garment regions to which textures
are transferred.
Next, to reduce the influence of the color information
in the original rendered images and facilitate the
application of new texture colors and patterns, we convert
the extracted garment regions to grayscale.
Furthermore, we apply linear luminance range compression
to the grayscale images to suppress the influence of
strong intensity variations in the original images while
retaining information about garment shading and geometry.
We use the Describable Textures Dataset
(DTD)~\citesupport{sup:cite:dtd} as the source of textures applied
to the garments.
DTD consists of 47 texture categories, all of which are
used as texture candidates in this study.
For each garment image, texture images are randomly
selected from DTD, with the random seed fixed at 42
to ensure reproducibility.
When the upper- and lower-body garments consist of
separate garment components, such as a top and a skirt
or a top and pants, textures are selected independently
for each garment component to apply different colors
and patterns.

We use StyleID~\citesupport{sup:cite:styleid} for texture transfer.
StyleID is a method that utilizes attention features
from a pretrained diffusion model to transfer colors
and local textures from a style image while preserving
the structure of a content image, without requiring
additional training.
In this study, the garment regions after grayscale
conversion and luminance compression are used as
content images, and the texture images selected from
DTD are used as style images for texture transfer
using StyleID.
The above procedure is applied to each rendered image
using eight different textures, generating eight garment
images with different colors and patterns from a single
garment geometry.
This enables the diversification of training images
without modifying the corresponding sewing patterns,
while retaining features derived from the original
garment geometry.

\subsection{Garment Transfer Using InsertAnything}
\label{sup:subsec:sup_garment_transfer}

To convert the garment images with different colors and
patterns generated in the previous subsection into
images of real people wearing the garments, we perform
garment transfer onto person images using
InsertAnything~\citesupport{sup:cite:insertanything}.
InsertAnything is a reference-based image editing
method that inserts an object from a reference image
into a specified region of another image.
It adapts the reference object to the target image
while preserving its characteristics.
In this study, the garment images generated in the
previous subsection are provided as reference images,
and diverse clothed-person images are generated by
replacing the garment regions in person images.

We use person images from
SHHQ-1.0~\citesupport{sup:cite:shhq}.
First, the garment masks constructed in the previous
subsection are applied to the reference garment images
to extract only the garment regions.
Padding is added around the bounding box of each
extracted region, which is then converted into a square
image and resized to $512\times512$ pixels.
For the person images, FASHN Human Parser is used to
extract garment regions, including tops, dresses,
skirts, pants, belts, and scarves.
The bounding box of the extracted garment regions is
extended downward, and regions corresponding to the
face, hair, hands, and feet are excluded to construct
a mask for garment replacement.
The input to InsertAnything is a concatenated image
with a resolution of $1024\times512$ pixels, in which
the reference garment image is placed on the left
and the region to be edited in the person image is
placed on the right.
The reference garment image on the left is not edited,
and the replacement mask is applied only to the person
image on the right.
FLUX.1-Redux-dev and FLUX.1-fill-dev are used for image
generation, and the garment region in the person image
is inpainted using the features of the reference
garment image as conditioning information.
Rather than creating an image in which the original
garment worn by the person has been removed in advance,
we directly input the original person image and the
replacement mask to generate a new garment image
within the specified region.

To retain information about the geometry, colors,
and patterns of the reference garment, an image in
which the garment region is separated from the
background using a mask is provided as the reference
condition.
However, the contour of the reference garment is not
directly imposed on the shape of the mask in the
person image.
Instead, garment geometry is reflected through the
features of the reference image and the conditioning
mechanism of InsertAnything.
After generation, the generated region of the person
image is placed back at its original position in the
original person image.
This produces a clothed-person image that retains the
background and unedited regions of the original image.
Person images and reference garment images are paired
on a one-to-one basis by matching their respective
image lists in a fixed order.
Each of the eight garment images with different colors
and patterns generated from a single original garment
image in the previous subsection is transferred onto
a different person image.
This generates images that differ not only in garment
colors and patterns but also in the wearers.
Through these procedures, the original garment images
are converted into images of real people wearing the
garments while referring to the characteristics of
the original garments, thereby augmenting the
clothed-person images used to train the sewing pattern
generation model.

\subsection{Image Filtering Based on Garment Lengths}
\label{sup:subsec:sup_image_selection}

Garment transfer onto person images using InsertAnything
may produce images in which sleeve lengths or lower-body
garment lengths differ substantially from those of the
reference garments.
Therefore, we apply FASHN Human Parser to the generated
images to extract garment regions and use MediaPipe Pose
Landmarker~\citesupport{sup:cite:mediapipe} to estimate the positions
of the shoulders, elbows, wrists, hips, and ankles.
The generated images are then selected primarily based
on changes in sleeve lengths and lower-body garment
lengths.

The lower-body garment length is calculated as a relative
length by normalizing the distance from the hip position
to the lower edge of the garment by the distance from
the hip to the ankle.
If the difference in relative length between the reference
image and the generated image exceeds 0.30, the generated
image is excluded from the dataset.
For sleeve lengths, the position reached by the garment
region along the arm line connecting the shoulder, elbow,
and wrist is determined separately for the left and right
arms and normalized by the corresponding arm length.
If the difference from the reference image exceeds 0.25,
the generated image is excluded from the dataset.

This procedure excludes images in which garment lengths
have changed substantially during image generation while
reducing the influence of differences in wearer body
proportions and person sizes in the images.

\subsection{Implementation and Evaluation Details}
\label{sup:subsec:sup_experimental_setup}
\label{sup:subsec:sup_evaluation_metrics}

In the experiments, GarmentCodeData
was used as the source dataset of garment images and sewing
patterns. Among the available data, we used rendered images
of clothed human bodies and corresponding sewing patterns
for 3,451 garments.
For texture images used to diversify garment colors and
patterns, we used the Describable Textures Dataset
(DTD)~\citesupport{sup:cite:dtd}, which contains 5,640 images across
47 categories.
We also used SHHQ-1.0~\citesupport{sup:cite:shhq} as the source of
real person images for garment transfer, selecting 27,467
images from its 40,000 full-body person images.
The experiments were conducted on a PC equipped with
a single NVIDIA GeForce RTX 4080 GPU with 24~GB of VRAM.
The implementation was based on Python~3.12 and
PyTorch~2.2 as the deep learning framework.

\begin{figure}[!t]
\centering
\includegraphics[width=.9\linewidth]{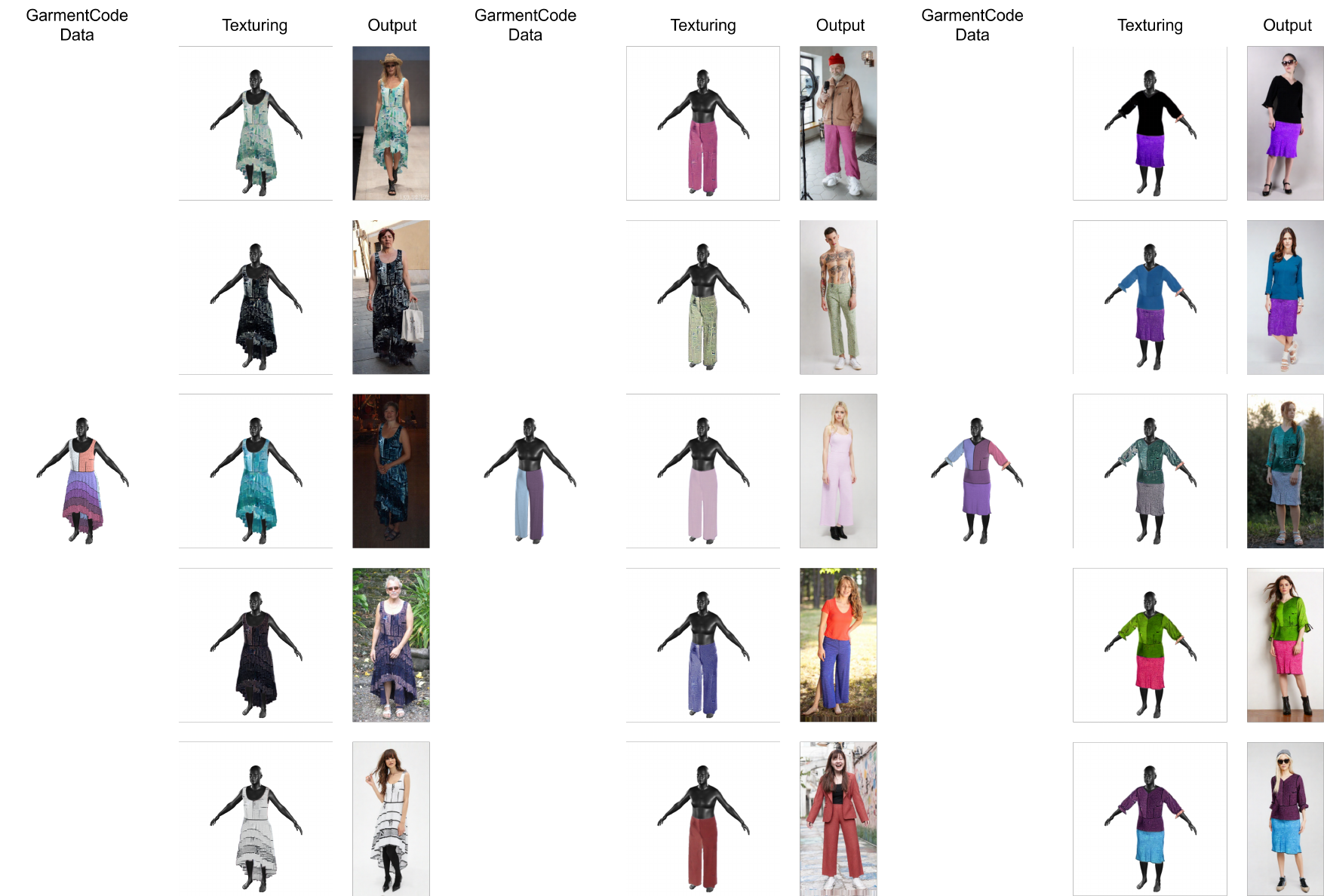}
\caption{Qualitative results of the proposed dataset
construction method for three representative examples.
For each example, the GarmentCodeData rendering,
the texture-diversified garment image, and the final
clothed-person image generated using InsertAnything
are shown from left to right.}
\label{sup:fig:result}
\end{figure}

The constructed dataset was evaluated from two
perspectives: the proximity of the distribution of
the generated clothed-person images to that of real
images, and the performance of the sewing pattern
generation model trained on the constructed dataset.

First, the Fr\'{e}chet Inception Distance (FID)~\citesupport{sup:cite:fid} was used to evaluate the realism of the
generated clothed-person images.
FID measures the distance between feature distributions
extracted from sets of generated and real images.
A lower FID indicates that the distribution of the
generated images is closer to that of real images.
In this study, FID was calculated between real images
and the rendered images from GarmentCodeData, as well
as between real images and the images generated using
the proposed method.
These values were compared to evaluate whether the
proposed method brought the distribution of the
generated images closer to that of real images.

To qualitatively assess how the training data affected sewing pattern generation from real photographs, we compared two models based on Stable Diffusion~\citesupport{sup:cite:ldm}. We used the same model architecture and training settings for both models and varied only the garment images used for training. One model was trained on GarmentCodeData renderings and the other on images from the proposed dataset.

\subsection{Qualitative Results of Data Augmentation}
\label{sup:subsec:sup_experimental_results}

\subsubsection{Garment Appearance and Transfer Results}
\label{sup:subsubsec:sup_augmentation_results}

Fig.~\ref{sup:fig:result} shows three examples of data
augmentation results obtained using the proposed method.
For each example, the original rendered image of a clothed
human body, the garment image with diversified colors and
patterns generated using StyleID, and the clothed-person
image obtained by transferring the garment onto a person
image using InsertAnything are shown from left to right.

Texture transfer using StyleID enabled the generation
of garment images with diverse appearances by applying
different colors and patterns to the same garment geometry
while retaining its geometric characteristics.
\begin{figure}[!t]
\centering

\begin{minipage}{0.32\linewidth}
    \centering
    \includegraphics[width=\linewidth,height=30mm,keepaspectratio]
    {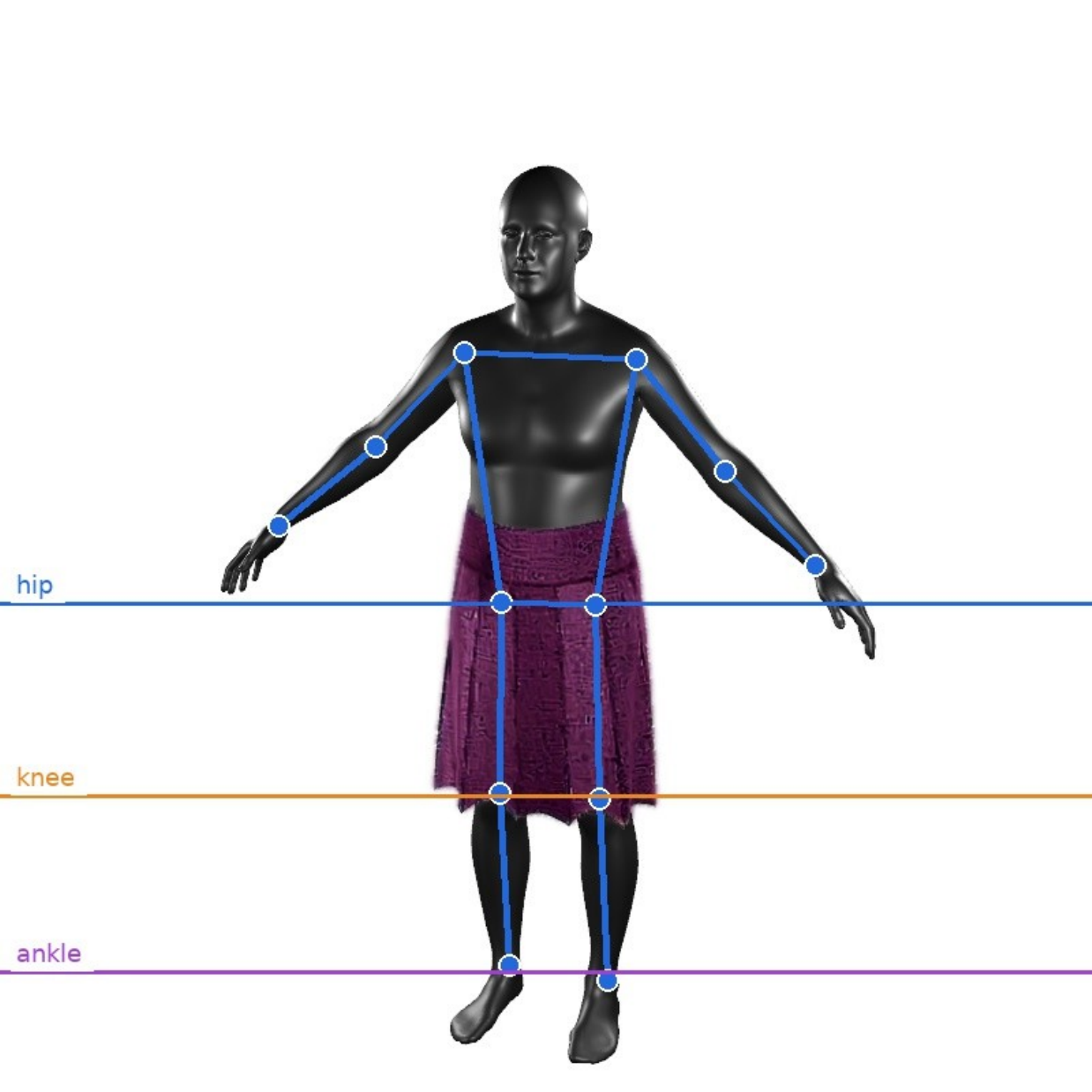}
    \subcaption{Reference}
    \label{sup:fig:filter_reference}
\end{minipage}
\hfill
\begin{minipage}{0.32\linewidth}
    \centering
    \includegraphics[width=\linewidth,height=30mm,keepaspectratio]
    {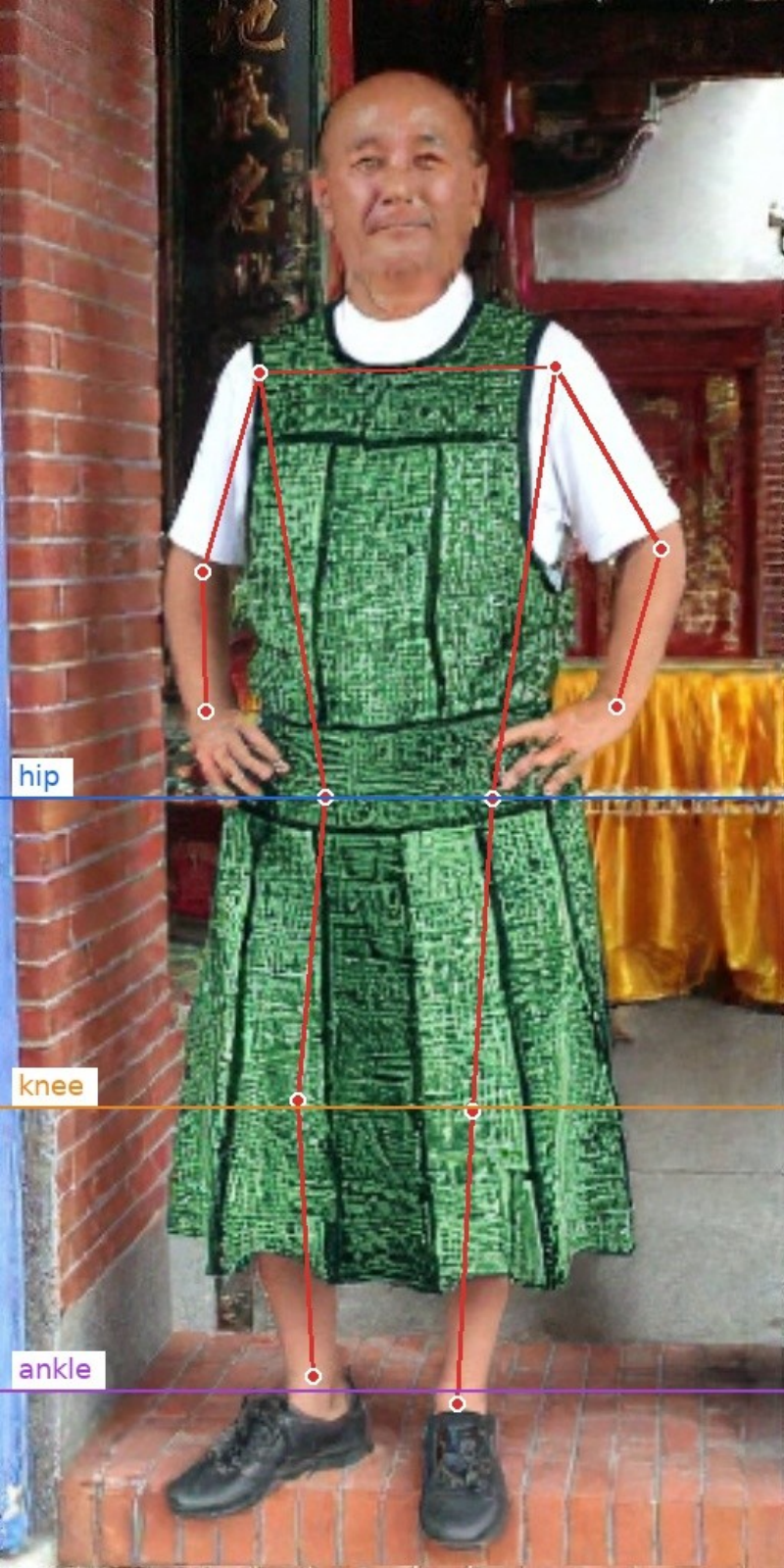}
    \subcaption{Rejected}
    \label{sup:fig:filter_ng}
\end{minipage}
\hfill
\begin{minipage}{0.32\linewidth}
    \centering
    \includegraphics[width=\linewidth,height=30mm,keepaspectratio]
    {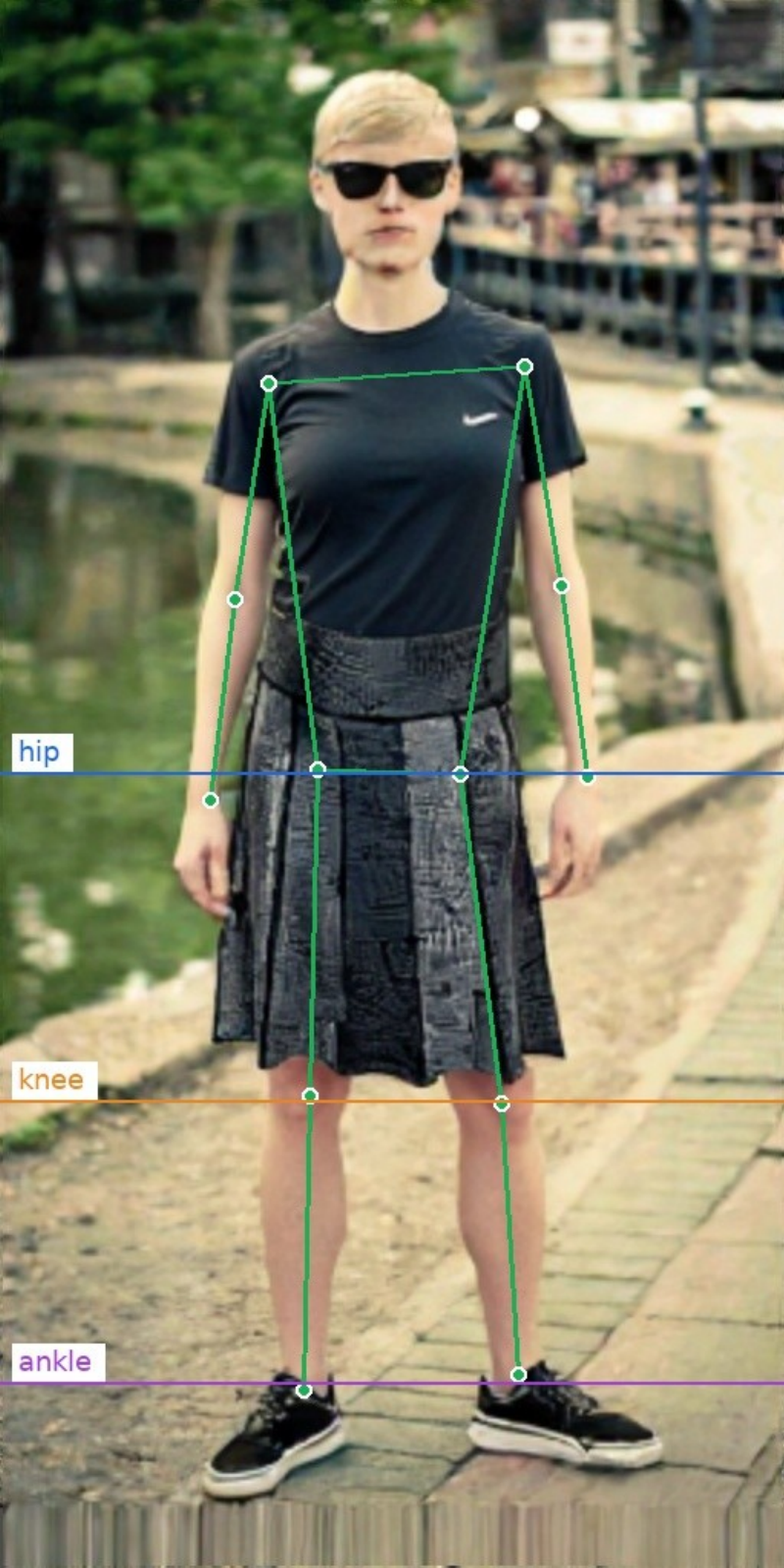}
    \subcaption{Accepted}
    \label{sup:fig:filter_ok}
\end{minipage}

\caption{Examples of automatic filtering based on
sleeve and lower-body garment lengths.
Blue, orange, and purple lines indicate the waist,
knee, and ankle levels, respectively.
Generated images with garment length differences
exceeding the predefined thresholds relative to
the reference are rejected.}
\label{sup:fig:filter_examples}

\end{figure}
\begin{table}[!t]
    \centering
    \caption{FID comparison of each image set against
    the SHHQ-1.0 real-image dataset.}
    \label{sup:tab:fid_results}
    \begin{tabular}{lc}
        \toprule
        Image set & FID \\
        \midrule
        GarmentCodeData               & 219.20 \\
        After applying StyleID        & 195.63 \\
        After applying InsertAnything & 34.78 \\
        Final dataset                 & \textbf{25.89} \\
        \bottomrule
    \end{tabular}
\end{table}
\begin{figure}[!t]
\centering

\begin{minipage}{0.48\linewidth}
    \centering
    \includegraphics[width=\linewidth,height=40mm,keepaspectratio]
    {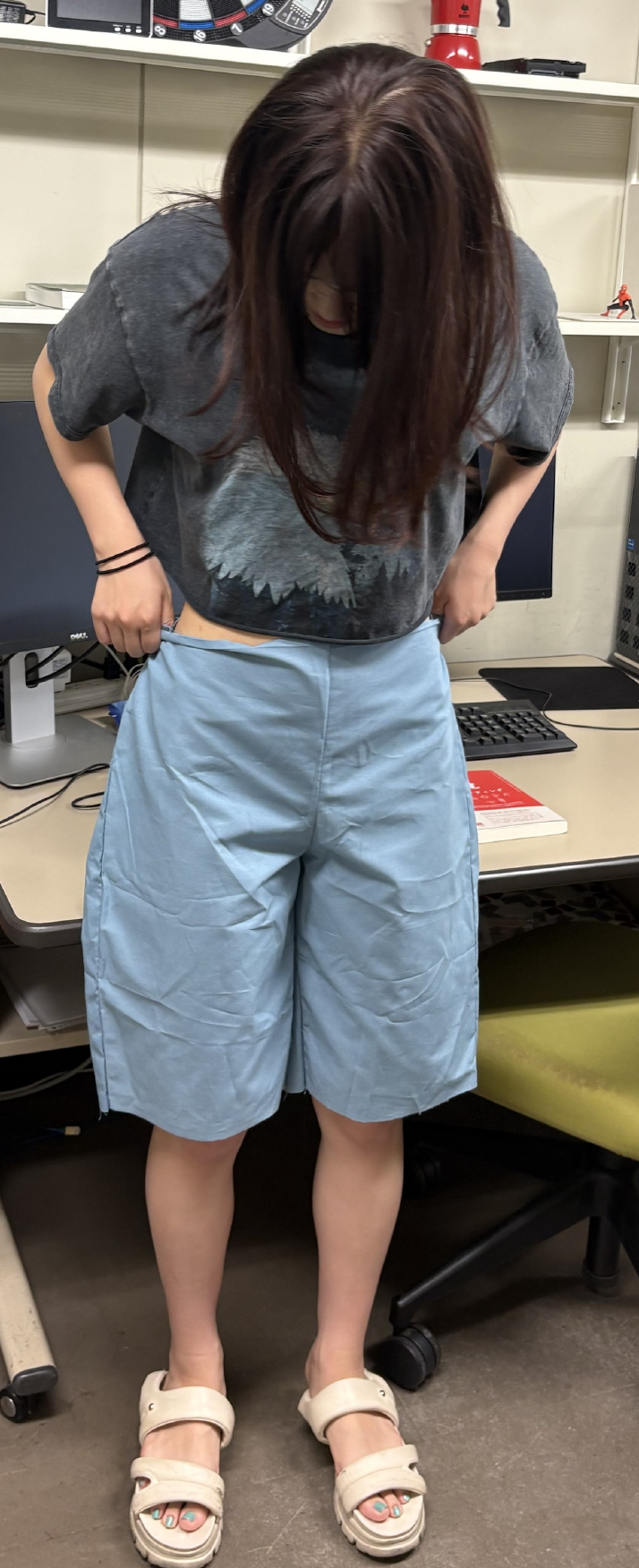}
    \subcaption{Input}
    \label{sup:fig:pattern_input}
\end{minipage}
\hfill
\begin{minipage}{0.48\linewidth}
    \centering
    \includegraphics[width=\linewidth,height=40mm,keepaspectratio]
    {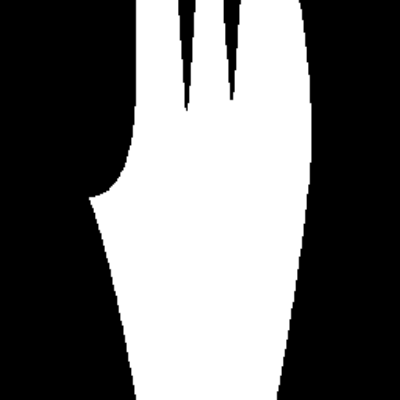}
    \subcaption{Ground truth}
    \label{sup:fig:pattern_gt}
\end{minipage}

\vspace{2mm}

\begin{minipage}{0.48\linewidth}
    \centering
    \includegraphics[width=\linewidth,height=40mm,keepaspectratio]
    {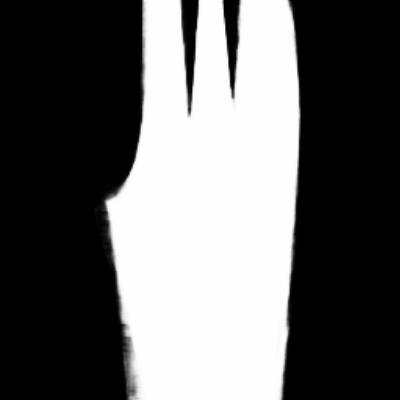}
    \subcaption{Result of the model trained on
    the proposed dataset}
    \label{sup:fig:pattern_proposed}
\end{minipage}
\hfill
\begin{minipage}{0.48\linewidth}
    \centering
    \includegraphics[width=\linewidth,height=40mm,keepaspectratio]
    {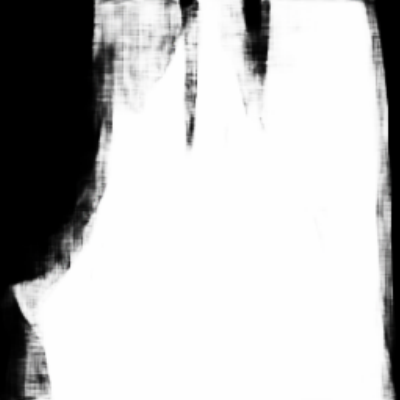}
    \subcaption{Result of the model trained on
    GarmentCodeData}
    \label{sup:fig:pattern_gc}
\end{minipage}

\caption{Comparison of sewing pattern generation
results for a real image
(input caption: right back pants panel).}
\label{sup:fig:pattern_result_comparison}

\end{figure}
For outfits consisting of separate upper- and lower-body
garments, different textures were applied to individual
garment components, enabling the generation of garment
images with different colors and patterns for each
component.
Furthermore, transferring the generated garment images
onto different person images using InsertAnything
produced clothed-person images that reflected the colors
and patterns of the reference garments.
This enabled the generation of multiple clothed-person
images with different garment colors, patterns, and
wearers for the same garment geometry.
A total of 27,467 clothed-person images were generated.
By associating each generated image with the sewing
patterns corresponding to the original garment, we
constructed a paired dataset consisting of garment
images and sewing patterns.

\subsubsection{Garment Length-Based Filtering Results}
\label{sup:subsubsec:sup_image_selection_results}

For the 27,467 generated images, sleeve lengths and
lower-body garment lengths in the reference and generated
images were compared as relative lengths normalized by
the corresponding body segment lengths to evaluate
changes in garment geometry caused by image generation.
As a result, 12,709 images were retained in the final
dataset, as the changes in sleeve lengths and lower-body
garment lengths were within their respective predefined
thresholds, indicating that the geometric characteristics
of the reference garments were retained within the
specified ranges.
Fig.~\ref{sup:fig:filter_examples} shows examples of the
image selection process.
The estimated skeletal landmarks and reference lines
corresponding to the waist, knee, and ankle levels are
shown for both the reference and generated images.
The skirt in Fig.~\ref{sup:fig:filter_reference} is knee-length,
whereas the skirt in Fig.~\ref{sup:fig:filter_ng} extends
below the knees.
These results confirm that comparing lower-body garment
lengths normalized by body segment lengths enables the
automatic exclusion of generated images whose garment
geometry differs substantially from that of the
reference garment.

\subsection{Quantitative Evaluation of the Augmented Dataset}
\label{sup:subsec:sup_dataset_evaluation}
\label{sup:subsec:sup_augmentation_discussion}

\subsubsection{Comparison of Image Distributions Using FID}
\label{sup:subsubsec:sup_image_realism}

Using SHHQ-1.0 as the reference dataset of real person
images, FID was calculated for the rendered images from
GarmentCodeData, the images after texture transfer using
StyleID, and the images after garment transfer onto
person images using InsertAnything.
Table~\ref{sup:tab:fid_results} shows the FID values for
each image set.
The FID values were 219.20 for the rendered images,
195.63 after applying StyleID, and 34.78 after applying
InsertAnything.
Furthermore, the FID between the entire final dataset
and SHHQ-1.0 was 25.89.

The application of StyleID reduced FID from 219.20
to 195.63, and subsequent garment transfer onto person
images using InsertAnything further reduced FID
substantially to 34.78.
The FID of the entire final dataset was 25.89.
These results confirm that the proposed image generation
process brought the distribution of the GarmentCodeData
rendered images closer to that of real images.
The FID evaluation confirmed that the proposed method
transformed the distribution of the rendered images
from GarmentCodeData into a distribution closer to
that of real images.
In particular, garment transfer onto person images
appears to have contributed substantially to reducing
the appearance gap between 3D rendered images and
real images.

\subsubsection{Impact of Data Augmentation on Sewing Pattern Generation}

\label{sup:subsubsec:sup_pattern_generation_performance}

The main manuscript reports the quantitative comparison on real
photographs between the model trained on GarmentCodeData renderings
and the model trained on images from the proposed dataset.
The following example illustrates how the choice of training data
affected the generated pattern.
Fig.~\ref{sup:fig:pattern_result_comparison} compares the two models'
predictions for a right back pants panel from the same input photograph.
The model trained on the proposed dataset reproduced the outer contour
and the indentation near the top of the ground-truth pattern more
clearly. The model trained on GarmentCodeData renderings produced
a less distinct contour that deviated more from the ground truth.

\renewcommand{\bibfont}{\small}
\setlength{\bibsep}{2pt}
{\renewcommand{\refname}{References}

}
\end{document}